\documentclass[10pt,twocolumn,letterpaper]{article}

\usepackage[pagenumbers]{cvpr} 

\renewcommand{\paragraph}[1]{\vspace{.3em}\noindent\textbf{#1.}}

\RequirePackage[T1]{fontenc}
\RequirePackage{multirow}
\RequirePackage{colortbl}
\RequirePackage{tabularx}
\newcolumntype{C}{>{\centering\arraybackslash}X}
\newcolumntype{L}{>{\raggedright\arraybackslash}X}
\RequirePackage{xspace}
\RequirePackage{amssymb}
\RequirePackage{bm}
\RequirePackage{wrapfig}
\RequirePackage{capt-of}
\RequirePackage{algorithm}
\RequirePackage{algpseudocode}

\usepackage{amsmath,amsfonts,bm}

\def\1{\bm{1}}

\DeclareMathAlphabet{\mathsfit}{\encodingdefault}{\sfdefault}{m}{sl}
\SetMathAlphabet{\mathsfit}{bold}{\encodingdefault}{\sfdefault}{bx}{n}

\definecolor{tabhead}{HTML}{EEF1F4}
\definecolor{oursbg}{HTML}{E7F0FB}
\definecolor{tabsub}{HTML}{F6F7F9}

\newcommand{\ourmethod}{FROST\xspace}

\newcommand{\shsonn}{ShapeNet\,$\Rightarrow$\,SONN\xspace}
\newcommand{\shcod}{ShapeNet\,$\Rightarrow$\,CO3D\xspace}
\newcommand{\mnsonn}{ModelNet\,$\Rightarrow$\,SONN\xspace}
\newcommand{\suppl}{\textbf{\textit{Suppl.}}\xspace}

\definecolor{cvprblue}{rgb}{0.21,0.49,0.74}
\usepackage[pagebackref,breaklinks,colorlinks,allcolors=cvprblue]{hyperref}
\makeatletter\def\theHALG@line{\thealgorithm.\arabic{ALG@line}}\makeatother 

\def\confName{CVPR}
\def\confYear{2027}

\title{Exemplar-Free Few-Shot Class-Incremental Learning with Frozen Statistics}

\author{
Vishal Thengane$^{1,2}$ \qquad
Yunpeng Li$^{3}$ \qquad
Lu Yin$^{1}$ \\
Abdesselam Bouzerdoum$^{2}$ \qquad
Son Lam Phung$^{2}$ \qquad
Xiatian Zhu$^{1,\dagger}$ \\[0.5em]
$^{1}$University of Surrey, United Kingdom \qquad
$^{2}$University of Wollongong, Australia \\
$^{3}$King's College London, United Kingdom \\[0.5em]
$^{\dagger}$Corresponding author
}

\begin{document}
\maketitle

\begin{abstract}

  Adapting pretrained encoders for 2D and 3D few-shot class-incremental learning (FSCIL) remains challenging.
  Existing pipelines either store raw exemplars, raising privacy concerns, or apply incremental tuning that overfits scarce novel data and causes catastrophic \emph{forgetting}.
  We show this overhead is unnecessary: analytical registration on a base-adapted frozen encoder suffices without replay.
  We propose \emph{\textbf{FRO}zen \textbf{ST}atistics} (\ourmethod), a dual-memory framework that decouples streaming imbalance bias from few-shot estimation variance.
  First, our correlation memory (\emph{CorrMem}) accumulates closed-form sufficient statistics for an exact ridge classifier via additive, non-destructive updates, eliminating exemplars.
  Because unnormalised statistics scale with sample count, sparse novel classes \emph{drown} beneath abundant base logits.
  Closed-form inverse-frequency weighting removes this bias, yet few-shot ridge weights still exhibit high estimation variance.
  To counter this, our prototype memory (\emph{ProtoMem}) maintains a single normalised centroid per class, anchoring categories in a sample-invariant geometric space.
  Parameter-free logit fusion then unites \emph{CorrMem}'s global covariance awareness with \emph{ProtoMem}'s low-variance matching to balance base retention and novel accuracy.
  Across three image and four point-cloud benchmarks, including synthetic-to-real transfer, \ourmethod{} outperforms complex incremental methods and sets a new exemplar-free state of the art in last-session accuracy, gaining up to \textbf{+19.2} points on FGVC-Aircraft and \textbf{+17.5} on CO3D. Code will be released at \url{https://github.com/X-UP-SI/FROST}.

\end{abstract}
\section{Introduction}
\label{sec:intro}

\begin{figure}[!tb]
  \includegraphics[width=\linewidth]{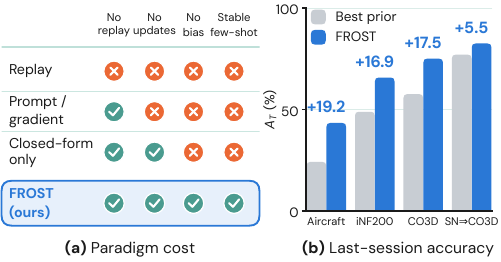}
  \caption{\ourmethod at a glance. \textbf{(a)} Prior FSCIL paradigms pay for exemplars, weight updates, base-class bias, or unstable few-shot estimates; \ourmethod avoids all four. \textbf{(b)} Last-session accuracy $\mathcal{A}_T$ of \ourmethod against the best baseline (LGSP-P~\citep{jiang2025revisiting} on images, FLEG~\citep{li2025geometric} on point clouds), with gains above each pair.}
  \label{fig:teaser}
\end{figure}
%

Open-world perception continually encounters novel object categories in images and point clouds~\citep{xiao2024survey, yue2018lidar, thengane2025foundational}.
Few-shot class-incremental learning (FSCIL) formalises this challenge~\citep{tao2020few, masana2022class}: following a data-rich base session, a model must absorb novel classes from scarce examples and retain all prior knowledge without revisiting raw historical data to protect privacy.
To compensate for extreme sparsity, the field increasingly turns to the strong visual priors of large-scale pretrained encoders~\citep{radford2021learning, zhou2024uni3d}.
Yet adapting these foundation models into stable continual learners poses a central question: how can an exemplar-free model absorb novel classes without degrading over time?
We show that answering this question requires overcoming three sequential bottlenecks: \emph{forgetting}, \emph{drowning}, and high estimation variance when novel classes have only a few samples.

Existing FSCIL methods for images~\citep{zhou2022forward, belouadah2020scail} and point clouds~\citep{chowdhury2022few, tan2024cross} either compromise privacy to avoid forgetting or succumb to it directly (Fig.~\ref{fig:teaser}(a)).
Replay-based pipelines store raw exemplars to stabilise old classes, directly violating the privacy and memory constraints that motivate FSCIL.
Conversely, recent exemplar-free pipelines rely on prompt tuning, geometric auxiliary heads, or per-session gradient updates on adapters~\citep{cheraghian2024canonical, ahmadi2024foundation, li2025geometric, jiang2025revisiting}.
Under few-shot supervision, these gradient updates overfit the sparse novel batch and catastrophically overwrite earlier-session knowledge, a failure mode we call \emph{forgetting}.
We argue that once a strong pretrained representation is adapted on the base session, neither incremental cost is necessary to absorb novel categories.
Rather, keeping this adapted representation frozen allows new classes to be registered analytically upon a stationary feature manifold, entirely avoiding both replay and destructive weight updates.

This points to a fundamentally different route: if the encoder is frozen, a class can be registered by \emph{accumulating statistics} rather than \emph{optimising weights}.
Under this paradigm, no gradient step can overwrite earlier knowledge, and no exemplar needs to be stored: a model cannot forget what it never overwrites.
Closed-form analytical solvers realise this by computing an exact linear classifier from streaming correlations of randomly projected frozen features~\citep{hoerl1970ridge,rahimi2007random,mcdonnell2023ranpac}, yielding order-independent updates without per-session tuning.
Deploying this mechanism directly in FSCIL, however, exposes the second bottleneck.
Because unnormalised sufficient statistics scale linearly with each class's sample count, extreme class imbalance skews the decision boundary towards data-rich base classes and suppresses few-shot novel categories.
This sample-size logit bias causes unnormalised solvers to misclassify over 70\% of novel test samples as base classes on average, a failure mode we term \emph{drowning}.
Freezing alone thus buys exemplar-free retention at the price of novel-class collapse.

To resolve this trade-off, we propose \emph{\textbf{FRO}zen \textbf{ST}atistics} (\ourmethod), a dual-memory architecture over a base-adapted, permanently frozen encoder.
To eliminate forgetting without replay, we introduce a correlation memory (\emph{CorrMem}) that accumulates streaming feature correlations to maintain a discriminative closed-form ridge classifier; because these statistics grow strictly by addition, nothing is overwritten.
To prevent drowning, CorrMem weights every sample by the inverse of its class size, removing sample-size bias in closed form while keeping the update additive and exact.
Class balancing, however, exposes the third bottleneck: inverting global feature correlations on just a few novel samples yields ridge weight vectors with high estimation variance.
To counter this variance, we design a complementary prototype memory (\emph{ProtoMem}) that represents every class by a single normalised centroid, trading cross-class covariance inversion for a far more stable geometric estimate under few-shot supervision.
Finally, a parameter-free logit fusion combines both heads without test-time tuning, pairing CorrMem's global covariance discrimination with ProtoMem's low-variance prototype matching.
Taken together, these components resolve all three bottlenecks: \ourmethod stays exemplar-free because nothing is overwritten, and remains accurate, as no class drowns while every few-shot class is anchored by a stable prototype.

Our \emph{contributions}:
\textbf{(i)} We show that frozen-backbone FSCIL hinges on three sequential bottlenecks: forgetting, drowning (where unnormalised solvers misclassify over 70\% of novel test samples as base classes on average), and few-shot estimation variance that persists after class balancing.
\textbf{(ii)} We propose \ourmethod, a simple exemplar-free framework over a frozen feature manifold whose class-balanced correlation memory (\emph{CorrMem}) eliminates forgetting and sample-size bias, while its prototype memory (\emph{ProtoMem}) curbs the remaining few-shot variance via parameter-free logit fusion.
\textbf{(iii)} Across three image (CUB-200, iNF200, FGVC-Aircraft) and four point-cloud benchmarks (ModelNet40, ShapeNet, ScanObjectNN, CO3D), \ourmethod sets a new SOTA in last-session accuracy, gaining up to \textbf{+19.2} points on FGVC-Aircraft and \textbf{+17.5} points on CO3D (Fig.~\ref{fig:teaser}(b)) while preserving base retention.
\section{Related Work}
\label{sec:related}

\subsection{Pretrained Models}

Transferable visual representations for images and point clouds have progressed along a shared trajectory from specialised architectures to large-scale pretrained encoders.
Image recognition matured through large-scale supervised pretraining~\citep{deng2009imagenet} and vision transformers~\citep{dosovitskiy2021an}.
In parallel, 3D perception moved from multi-view images~\citep{su2015multi}, voxels~\citep{maturana2015voxnet}, and meshes~\citep{masci2015geodesic} to PointNet~\citep{qi2017pointnet} and PointNet++~\citep{qi2017pointnetpp}, then continuous convolutions~\citep{li2018pointcnn,wu2019pointconv}, dynamic graphs~\citep{wang2019dynamic}, and point transformers~\citep{zhao2021ptv1,wu2024ptv3}.
Large-scale foundation pretraining further raises the feature ceiling across modalities, including image-language models such as CLIP~\citep{radford2021learning} and 3D foundation models such as Uni3D~\citep{zhou2024uni3d}.
While these encoders transfer strongly under a fixed taxonomy, they remain closed-world learners: without a principled retention mechanism, absorbing novel categories under few-shot supervision induces catastrophic forgetting of established decision boundaries.

\subsection{Few-Shot Class-Incremental Learning}

FSCIL requires absorbing novel classes from few-shot supervision while retaining all previously observed labels~\citep{tao2020few,masana2022class}.
In 2D, early methods preserve prior knowledge through topology constraints~\citep{tao2020few}, distillation~\citep{li2017learning,castro2018end}, classifier recalibration~\citep{belouadah2019il2m,belouadah2020scail}, and subspace regularisation~\citep{akyurek2022subspace}.
Later designs expand few-shot plasticity with evolving classifiers or soft subnetworks~\citep{zhang2021few,kang2023soft}, prototype and margin refinements~\citep{zhu2021self,zou2022margin}, and forward-compatible or boosted feature allocation~\citep{zhou2022forward,wang2022foster,kim2023warping}.
In 3D, Microshape~\citep{chowdhury2022few} formalises benchmark protocols and synthetic-to-real transfers, Semantic~\citep{cheraghian2021semantic} injects language-space class semantics via distillation and attention following earlier zero-shot studies~\citep{cheraghian2021synthesized}, and Cross-Domain~\citep{tan2024cross} balances old and new classes under domain shift using soft- and hard-label replay.
Across both modalities, relying on per-session gradient updates from sparse labelled batches forces a trade-off between catastrophic forgetting and privacy-violating exemplar buffers, motivating a shift to a stationary feature manifold.

\subsection{Analytical Solutions for FSCIL}

Foundation models~\citep{awais2023foundational,thengane2025foundational} lift few-shot performance in both modalities, yet most FSCIL pipelines still couple them with incremental gradient adaptation.
In 2D, prompt- and pool-based methods adapt frozen ViT or vision-language backbones with session-wise prompt updates~\citep{jiang2025revisiting,huang2024prompt,yoon2023prompt,park2024pretrained}.
In 3D, C3PR~\citep{cheraghian2024canonical} transfers CLIP~\citep{radford2021learning} through multi-view depth rendering, FM~\citep{ahmadi2024foundation} adapts Uni3D~\citep{zhou2024uni3d} with prompts and dual caching, and FLEG~\citep{li2025geometric} adds geometric branches to reduce language dependence.
Because these systems still rely on per-session prompts, auxiliary heads, or gradient updates, they overfit scarce novel batches and suffer from forgetting.
An alternative freezes the backbone and updates only a closed-form head: RanPAC~\citep{mcdonnell2023ranpac} shows that random-projection ridge regression~\citep{hoerl1970ridge,rahimi2007random} supports modality-agnostic continual learning on frozen embeddings without exemplars.
Under the extreme class imbalance of FSCIL, however, its unnormalised statistics scale with sample size and bias the logits against sparse novel categories, causing drowning.
Analytic class-incremental learners~\citep{zhuang2022acil,zhuang2023gkeal} share this closed-form update, and while AIR~\citep{fang2024air} rebalances per-class statistics for long-tailed streams, balanced ridge estimates still suffer from high estimation variance under few-shot supervision.
\ourmethod bridges training-free prototypes~\citep{wang2023prototype} and streaming ridge regression: freezing a base-adapted manifold eliminates forgetting, class-balanced correlation statistics (CorrMem) remove sample-size drowning, and sample-invariant prototypes (ProtoMem) curb the remaining few-shot variance.
\section{Methodology}
\label{sec:method}

\subsection{Problem Formulation}
\label{sec:formulation}

Few-shot class-incremental learning (FSCIL)~\citep{tao2020few,masana2022class} unfolds across a sequence of distinct training sessions $\mathcal{D}=\{\mathcal{D}_0,\mathcal{D}_1,\ldots,\mathcal{D}_T\}$.
During each session, the model receives a labelled dataset $\mathcal{D}_t=\{(\mathbf{x}_i^{(t)},y_i^{(t)})\}_{i=1}^{N_t}$, where the input $\mathbf{x}_i^{(t)}$ represents either a 2D image or a 3D point cloud, and $y_i^{(t)}\in\mathcal{C}_t$ denotes its corresponding class label.
By definition, the label sets across all sessions are strictly disjoint ($\mathcal{C}_i\,\cap\,\mathcal{C}_j=\emptyset$ for $i\neq j$).
Consequently, the cumulative label space evaluated after any session $t$ expands to $\mathcal{C}_{0:t}=\bigcup_{i=0}^{t}\mathcal{C}_i$.
The sequence begins with a base session ($t{=}0$) providing abundant supervision for the initial classes in $\mathcal{C}_0$.
Subsequent novel sessions ($t{>}0$) introduce new categories under extreme sparsity, restricting each novel class $c\in\mathcal{C}_t$ to a strict $K$-shot budget ($K \ll N_0\,/\,|\mathcal{C}_0|$).
Through this process, learning must remain strictly sequential and prohibit past exemplars: at session $t$, the model observes only the current dataset $\mathcal{D}_t$.
Following each update, evaluation is performed over the joint label space $\mathcal{C}_{0:t}$ without task identity.
The ultimate objective is to absorb sparse novel categories while preserving all prior decision boundaries.

\begin{figure*}[!tb]
  \centering
  \includegraphics[width=0.9\textwidth]{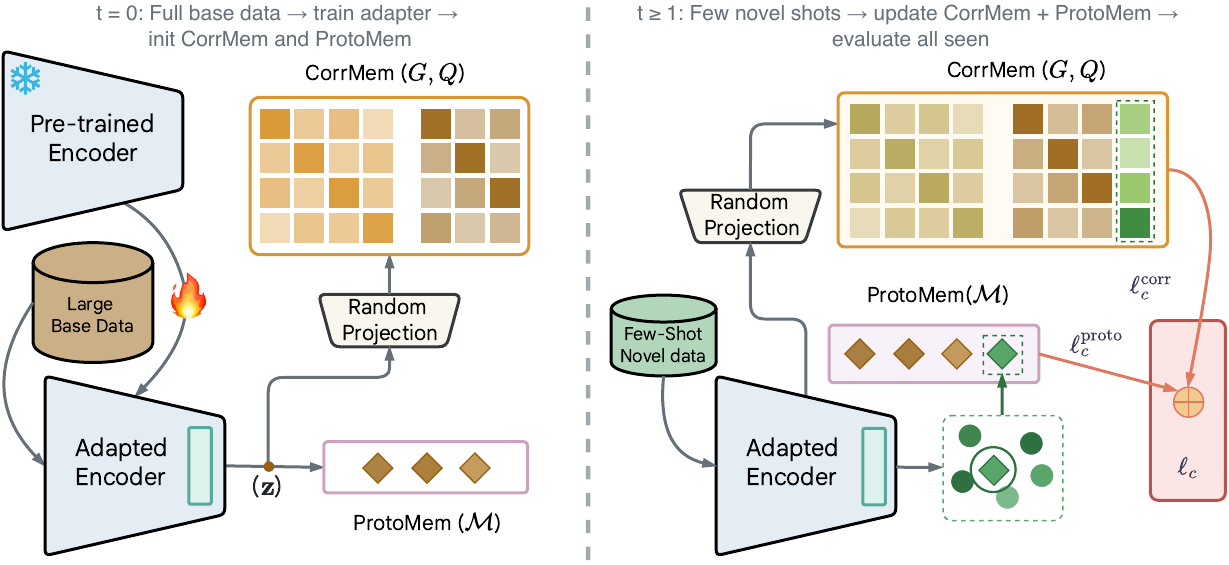}
  \caption{\textbf{Overview of \ourmethod.} At $t{=}0$, an adapter is trained on the base data and frozen; the frozen encoder $f^{\prime}_{\theta}$ initialises CorrMem $(\mathbf{G},\mathbf{Q})$ and ProtoMem $\mathcal{M}=\{\mathbf{p}_c\}$. At $t{\ge}1$, CorrMem absorbs the $K$-shot novel classes by an analytical update and ProtoMem stores their normalised centroids as low-variance class estimates. At inference, a parameter-free fusion of the two scores gives $\ell_c$.}
  \label{fig:overview}
\end{figure*}

\subsection{Method Overview}
\label{sec:overview}

As illustrated in Fig.~\ref{fig:overview}, \ourmethod decouples representation learning from incremental class registration across two stages.
First, to bridge the modality gap without disrupting the priors of the $d$-dimensional foundation model $f_{\theta}$, we insert a lightweight bottleneck adapter $\phi$~\citep{chen2022adaptformer} of inner width $d' \ll d$.
We optimise $\phi$ solely during the dense base session ($t{=}0$) and permanently freeze $f^{\prime}_{\theta} = \phi \circ f_{\theta}$, mapping every input $\mathbf{x}$ to a stationary embedding $\mathbf{z} = f^{\prime}_{\theta}(\mathbf{x}) \in \mathbb{R}^{d}$.
Second, this frozen manifold feeds two complementary non-parametric memories that register novel classes analytically without exemplars.
Correlation memory (\emph{CorrMem}) computes a closed-form ridge classifier from class-balanced streaming correlations, eliminating forgetting and drowning while leaving high estimation variance in few-shot weights (Sec.~\ref{sec:corr_mem}).
Prototype memory (\emph{ProtoMem}) counters this variance with a single $\ell_2$-normalised, sample-invariant centroid per class, trading cross-class covariance discrimination for statistical stability (Sec.~\ref{sec:proto_mem}).
Finally, a tuning-free logit fusion combines both heads, uniting global covariance awareness with low-variance prototype matching (Sec.~\ref{sec:fusion}).



\subsection{CorrMem: Correlation Memory}
\label{sec:corr_mem}

Serving as the primary engine for continual learning, CorrMem exploits the strict stationarity of the adapted encoder to construct a linear decision boundary via streaming feature correlations~\citep{rahimi2007random}.
To enhance the linear separability of the underlying manifold before accumulation, we project the latent embedding $\mathbf{z}$ into an expanded high-dimensional coordinate space $\mathbb{R}^{V}$ (where $V > d$) using a fixed random feature map.
This transformation is formally defined as:
\begin{equation}
\label{eq:randfeat}
  \mathbf{h}(\mathbf{z}) = \sigma\!\left(W_{\mathrm{rand}}^{\top}\,\mathbf{z}\right) \in \mathbb{R}^{V},
\end{equation}
where the projection matrix $W_{\mathrm{rand}}$ is sampled from a standard normal distribution and $\sigma$ applies an element-wise ReLU activation.
Because both this projection matrix and the underlying stationary encoder remain rigidly frozen, the mapped feature $\mathbf{h}(\mathbf{z})$ provides a perfectly stable coordinate space across all incremental sessions.

\paragraph{Sufficient Statistics Accumulation}
CorrMem compresses the entire observational history into two sufficient statistics, $(\mathbf{G}_t, \mathbf{Q}_t)$, which define the correlation memory.
We formalise their dimensions as follows:
\begin{equation}
\mathbf{G}_t \in \mathbb{R}^{V{\times}V}, \qquad
\mathbf{Q}_t \in \mathbb{R}^{V{\times}|\mathcal{C}_{0:t}|}.
\end{equation}
Here, $\mathbf{G}_t$ captures the global data manifold by accumulating class-agnostic second-moment feature correlations.
Concurrently, $\mathbf{Q}_t$ encodes class-specific cross-correlations, where each column aggregates the projected features belonging exclusively to a distinct category.

Upon receiving data from a novel session $\mathcal{D}_t$, CorrMem executes an exact analytical update.
This sequential accumulation proceeds as follows:
\begin{equation}
\label{eq:CorrMem_updates}
\mathbf{G}_t \leftarrow \mathbf{G}_{t-1} +
  \sum_{i \in \mathcal{D}_t}\mathbf{h}_i\,\mathbf{h}_i^{\top},
\quad
\mathbf{Q}_t \leftarrow \mathbf{Q}_{t-1} +
  \sum_{i \in \mathcal{D}_t}\mathbf{h}_i\,\mathbf{e}_{y_i}^{\top},
\end{equation}
where $\mathbf{h}_i \equiv \mathbf{h}(f^{\prime}_{\theta}(\mathbf{x}_i))$ represents the projected feature and $\mathbf{e}_{y_i}$ serves as the one-hot target vector.
Because this exact matrix pair fully encapsulates the optimal ridge solution for all prior sessions, raw historical data can be safely discarded: the incremental solution coincides, to machine precision, with batch ridge regression on all data seen so far.
This is the mechanism behind exemplar-free retention: replay exists to restore knowledge that gradient updates have overwritten, and CorrMem overwrites nothing.
Although maintaining the global covariance matrix $\mathbf{G}_t$ requires an $\mathcal{O}(V^2)$ storage capacity, this footprint remains strictly constant across all incremental tasks, avoiding the unbounded memory growth and privacy risks of exemplar replay.

\paragraph{Drowning: Logit Bias from Class Imbalance}
At any given incremental session $t$, the accumulated sufficient statistics yield the optimal ridge weights $W_t^{\mathrm{corr}}$ through an exact analytical inversion:
\begin{equation}
\label{eq:corr_weights}
  W_t^{\mathrm{corr}} = (\mathbf{G}_t + \lambda\, \mathbf{I})^{-1}\mathbf{Q}_t \in \mathbb{R}^{V{\times}|\mathcal{C}_{0:t}|},
\end{equation}
where $\lambda > 0$ denotes a Tikhonov regularisation penalty fixed during the base session.
While the resulting classifier $\ell^{\mathrm{corr}}_c(\mathbf{z}) = \bigl[\mathbf{h}(\mathbf{z})^{\top}\,W_t^{\mathrm{corr}}\bigr]_c$ performs well when classes are balanced and dense, it suffers from a structural vulnerability under few-shot incremental learning.
Because $\mathbf{Q}_t$ aggregates unnormalised feature sums, the $\ell_2$ norm of base-class columns scales with abundant base-session samples, whereas novel-class columns scale strictly with the sparse $K$-shot budget.
Factoring column $c$ of $\mathbf{Q}_t$ as $N_c\,\bar{\mathbf{h}}_c$, where $N_c$ denotes the total training sample count of class $c$ and $\bar{\mathbf{h}}_c$ is its empirical mean projected feature, makes this scaling bias explicit in the class logit:
\begin{equation}
\label{eq:drowning}
  \ell^{\mathrm{corr}}_c(\mathbf{z}) = N_c\;\mathbf{h}(\mathbf{z})^{\top}\,(\mathbf{G}_t + \lambda\,\mathbf{I})^{-1}\,\bar{\mathbf{h}}_c .
\end{equation}
Every class score carries a factor of its own sample count, so the sparse novel classes \emph{drown} under abundant base classes.
Freezing therefore removes forgetting but, on its own, transfers the imbalance of the stream into the logits.

\paragraph{Balanced Statistics}
\label{sec:balanced}
Eq.~\eqref{eq:drowning} also exposes how drowning can be removed in closed form.
The sample count $N_c$ enters each class score twice: explicitly, as the leading factor, and implicitly, through $\mathbf{G}_t$, whose accumulation is dominated by the abundant base classes.
We therefore weight every sample by the inverse of its class size, $w_i = 1/N_{y_i}$, in both sums of Eq.~\eqref{eq:CorrMem_updates}, which yields
\begin{equation}
\label{eq:balanced}
\begin{gathered}[b]
  \tilde{\mathbf{G}}_t = \sum_{c \in \mathcal{C}_{0:t}} \frac{1}{N_c}\sum_{i:\,y_i = c}\mathbf{h}_i\,\mathbf{h}_i^{\top},
  \hspace{8em}
  \\
  \hspace{2em}
  \ell^{\mathrm{corr}}_c(\mathbf{z}) = \mathbf{h}(\mathbf{z})^{\top}\,(\tilde{\mathbf{G}}_t + \lambda\,\mathbf{I})^{-1}\,\bar{\mathbf{h}}_c\,.
\end{gathered}
\end{equation}
Each class now contributes exactly one normalised second moment to $\tilde{\mathbf{G}}_t$ and one mean feature $\bar{\mathbf{h}}_c$ to the classifier, irrespective of its sample count, so $N_c$ no longer appears in the logits.
Because every FSCIL class arrives within a single session, $N_c$ is known at accumulation time, and the update remains additive, exact, and exemplar-free.
Such inverse-frequency weighting is a standard remedy for class imbalance~\citep{cui2019class,fang2024air,thengane2025climb3d}, and CorrMem henceforth denotes these balanced statistics.
While class balancing eliminates sample-size bias, inverting global correlations on just $K$ novel samples still leaves high estimation variance in few-shot ridge weights, motivating our prototype memory next.

\subsection{ProtoMem: Prototype Memory}
\label{sec:proto_mem}

To counter the few-shot estimation variance that class balancing cannot remove, we introduce ProtoMem $\mathcal{M}_t$ alongside the balanced ridge head.
Although Eq.~\eqref{eq:balanced} removes dependence on $N_c$, each novel class weight is still estimated from only $K$ samples, and inverting $\tilde{\mathbf{G}}_t$ amplifies noise along low-variance feature directions.
On the five point-cloud protocols, a five-shot balanced ridge vector reaches a cosine similarity of only 0.43--0.60 to its full-data counterpart, against 0.88--0.95 for a five-shot class mean.
The residual error after balancing is therefore predominantly variance rather than bias, as Sec.~\ref{sec:ablation_studies} supports.
ProtoMem curbs this instability by representing each class as a single centroid on the unit hypersphere, reducing inference to angular similarity.

\paragraph{Initialisation and Update}
ProtoMem is populated from the stationary encoder by storing $\ell_2$-normalised class centroids.
For the base session, the initial memory is:
\begin{equation}
\label{eq:protomem_init}
\mathcal{M}_0 = \{\mathbf{p}_c \mid c \in \mathcal{C}_0\},
\quad
\mathbf{p}_c = \frac{\boldsymbol{\mu}_c}{\|\boldsymbol{\mu}_c\|_2},
\end{equation}
where $\boldsymbol{\mu}_c = \frac{1}{N_c}\sum_{i=1}^{N_c}\mathbf{z}_i$ is the mean embedding of class $c$.
At each subsequent novel session, the memory expands by appending the new class centroids:
\begin{equation}
\label{eq:proto_update}
\mathcal{M}_t \leftarrow \mathcal{M}_{t-1} \cup \bigl\{\mathbf{p}_c \mid c \in \mathcal{C}_t\bigr\}.
\end{equation}
Like CorrMem, ProtoMem only grows, so it never forgets.

\paragraph{Sample-Invariant Scoring}
Inference in this geometric space evaluates cosine similarity on the $\ell_2$ hypersphere:
\begin{equation}
\label{eq:proto_logits}
\ell^{\mathrm{proto}}_c(\mathbf{z}) = \cos(\mathbf{z},\ \mathbf{p}_c), \qquad c\in\mathcal{C}_{0:t},\ \mathbf{p}_c\in\mathcal{M}_t.
\end{equation}
Unit normalisation makes each prototype independent of class sample size $N_c$, matching the scale invariance of the balanced ridge head.
An abundant base class and a sparse novel class are thus evaluated purely by their angular alignment with the input feature.
This nearest-centroid routing supplies the low-variance stability that the balanced ridge head lacks, at the cost of covariance awareness.

\subsection{Dual-Space Parameter-Free Ensembling}
\label{sec:fusion}

Balanced CorrMem captures cross-class covariance but suffers from estimation variance on few-shot classes, whereas ProtoMem is low-variance but ignores covariance.
To retain the strength of both inductive priors, \ourmethod combines their logits via a fixed linear ensemble:
\begin{equation}
\label{eq:fused_logits}
\ell_c(\mathbf{z}) = \alpha \, \ell^{\mathrm{corr}}_c(\mathbf{z}) + (1 - \alpha) \, \ell^{\mathrm{proto}}_c(\mathbf{z}).
\end{equation}

\paragraph{Robust Logit Ensemble}
Optimising hyperparameters on sparse $K$-shot validation sets invites severe overfitting.
We therefore do not tune the fusion weight $\alpha$; it is fixed once and shared across all incremental sessions.
At inference, each memory produces its logits independently, yielding the balanced ridge scores $\ell^{\mathrm{corr}}$ (Eq.~\eqref{eq:balanced}) and the prototype cosine similarities $\ell^{\mathrm{proto}}$ (Eq.~\eqref{eq:proto_logits}), which are combined via Eq.~\eqref{eq:fused_logits}.
Combining unconstrained ridge logits with bounded cosine similarities acts as a regularising ensemble that improves the balance between base and novel classes without validation tuning, keeping predictions stable across long incremental sequences.
Because $\alpha$ is fixed and both memories only grow, the fused classifier inherits the no-forgetting property of its parts.
\section{Experiments}
\label{sec:experiments}

\subsection{Experimental Setup}
\label{sec:exp_setup}

\paragraph{Datasets and protocols}
We evaluate \ourmethod across images and point clouds under $K{=}5$-shot incremental schedules.
For 2D images, we evaluate on CUB-200~\citep{wah2011caltech}, FGVC-Aircraft~\citep{maji2013fine}, and iNF200~\citep{van2018inaturalist} under the non-replay protocol established by \citet{jiang2025revisiting}.
CUB-200 and iNF200 start from 100 base classes and FGVC-Aircraft from 50, followed by ten 5-shot sessions of 10 novel classes (5 for FGVC-Aircraft); we use these fine-grained benchmarks because CIFAR-100 and miniImageNet overlap with ImageNet-21K.
For 3D point clouds, we utilise ModelNet40~\citep{wu20153d} and ShapeNet~\citep{chang2015shapenet} (synthetic), alongside ScanObjectNN (SONN)~\citep{uy2019revisiting} and CO3D~\citep{reizenstein2021common} (real scans), adopting the base-to-novel splits of \citet{chowdhury2022few}.
\emph{In-domain} protocols evaluate base and novel classes from the same distribution (ModelNet40, ShapeNet, CO3D; 20/20, 20/30, 25/25 base/novel classes).
\emph{Cross-domain} protocols evaluate generalisation by transferring a synthetic base session to real-scan novel classes (\mnsonn, \shsonn, \shcod{}; 26/11, 44/15, 15/50).
Further details are in \suppl~(A).

\paragraph{Evaluation metrics}
Following established FSCIL standards~\citep{chowdhury2022few,jiang2025revisiting}, we report base-session accuracy $\mathcal{A}_b$ after session~$0$, last-session accuracy $\mathcal{A}_T$ across all observed classes, and average session accuracy $\bar{\mathcal{A}}=\frac{1}{T+1}\sum_{t=0}^{T}\mathcal{A}_t$.
To explicitly quantify the severity of catastrophic forgetting, we evaluate the relative drop $\Delta = 100 \times |\mathcal{A}_T - \mathcal{A}_b| \,/\, \mathcal{A}_b$.
Because $\mathcal{A}_T$ can be artificially inflated by the mass of base classes, we also track the harmonic mean $\mathcal{H}=2\,(\mathcal{A}_b\,\mathcal{A}_n)\,/\,(\mathcal{A}_b+\mathcal{A}_n)$ to provide a strictly balanced evaluation of both base and novel class retention; for $\mathcal{H}$, the base-class and novel-class ($\mathcal{A}_n$) accuracies are both measured after the same session.
Finally, all reported metrics reflect averages computed across five distinct random seeds.

\paragraph{Implementation details}
The core \ourmethod architecture is strictly invariant across modalities; only the backbone encoder and base adapter differ.
2D image experiments employ ImageNet-21K pretrained ViT-B/16 with $224{\times}224$ resolution.
3D point-cloud experiments employ Uni3D-Base~\citep{zhou2024uni3d} processing $M{=}1024$ points via farthest-point sampling.
In both modalities, the lightweight adapter $\phi$ ($d'{=}64$) is optimised exclusively on the data-rich base session and permanently frozen thereafter.
It is trained with SGD until convergence: 100 epochs on CUB-200 and iNF200, 120 on FGVC-Aircraft, and only 10 on point clouds, which converge faster with no gain from longer schedules.
Every novel session updates the dual memories purely analytically, with no prompt tuning or gradient steps.
The ridge penalty $\lambda$ is determined exclusively on a 20\% base hold-out, using the balanced weights of Sec.~\ref{sec:balanced}.
Matching the principle established in Sec.~\ref{sec:fusion}, the parameter-free fusion weight is fixed globally at $\alpha{=}0.5$, and the projection dimension $V$ is set to $2000$.
All runs utilise a single NVIDIA A100 (64\,GB).
Additional implementation details are provided in \suppl~(B).

\paragraph{Comparators}
We benchmark against standard fine-tuning (FT).
For 2D images, we compare against rehearsal, boosting, and prompt-tuning frameworks (iCaRL~\citep{rebuffi2017icarl}, FOSTER~\citep{wang2022foster}, FACT~\citep{zhou2022forward}, Comp-FSCIL~\citep{zou2024compositional}, NC-FSCIL~\citep{yang2023neural}, TEEN~\citep{wang2023prototype}, RDI~\citep{zhou2024delve}, Yourself~\citep{tang2024rethinking}, Approx.~\citep{wang2024approximation}, L2P~\citep{wang2022learning}, DualPrompt~\citep{wang2022dualprompt}, CODA-P~\citep{smith2023coda}, PriViLege~\citep{park2024pretrained}, LGSP-P~\citep{jiang2025revisiting}).
For 3D point clouds, evaluated baselines include adapted 2D continuous learners (LwF~\citep{li2017learning}, IL2M~\citep{belouadah2019il2m}, ScaIL~\citep{belouadah2020scail}, EEIL~\citep{castro2018end}, FACT, Semantic~\citep{cheraghian2021semantic}), dedicated 3D architectures (Microshape~\citep{chowdhury2022few}, C3PR~\citep{cheraghian2024canonical}), and recent foundation-model adapters (FM~\citep{ahmadi2024foundation}, FLEG~\citep{li2025geometric}).

\subsection{Experimental Comparisons}
\label{sec:exp_comparisons}

These comparisons test the claims of Sec.~\ref{sec:method}: frozen accumulation retains earlier classes without exemplars, while balanced statistics and sample-invariant prototypes restore novel-class accuracy, with one architecture for 2D and 3D.

\paragraph{Image benchmarks (2D)}
\begin{table*}[tbh]
  \centering\small
  \setlength{\tabcolsep}{1.5mm}
  \caption{\textbf{Image benchmark comparison.} Performance is evaluated across base-class accuracy ($\mathcal{A}_b$), last-session accuracy ($\mathcal{A}_T$), average sequential accuracy ($\bar{\mathcal{A}}$), and relative performance drop ($\Delta\downarrow$). Best results are highlighted in \textbf{bold}. 
  }
  \begin{minipage}[t]{0.485\textwidth}
  \vspace{0pt}
  \centering
  \begin{tabularx}{\linewidth}[t]{l l *{4}{C}}
    \multicolumn{6}{c}{\textbf{(a) CUB-200}} \\
    \toprule
    \rowcolor{tabhead}
    \textbf{Method} & \textbf{Venue} & $\mathcal{A}_b$ & $\mathcal{A}_{T}$ & $\bar{\mathcal{A}}$ & $\Delta\downarrow$ \\
    \midrule
    iCaRL~\cite{rebuffi2017icarl} & CVPR'17 & 82.43 & 55.92 & 63.83 & 32.16 \\
    FOSTER~\cite{wang2022foster} & ECCV'22 & 85.02 & 60.42 & 69.78 & 28.93 \\
    RDI~\cite{zhou2024delve} & IJCAI'24 & 80.13 & 60.20 & 67.65 & 24.87 \\
    FACT~\cite{zhou2022forward} & CVPR'22 & 84.32 & 70.91 & 75.18 & 15.90 \\
    Comp-FSCIL~\cite{zou2024compositional} & ICML'24 & 83.67 & 72.80 & 76.72 & 12.99 \\
    NC-FSCIL~\cite{yang2023neural} & ICLR'23 & 83.52 & 73.80 & 77.32 & 11.64 \\
    L2P~\cite{wang2022learning} & CVPR'22 & 82.47 & 73.67 & 76.21 & 10.67 \\
    TEEN~\cite{wang2023prototype} & NeurIPS'23 & 84.03 & 75.61 & 78.11 & 10.02 \\
    Yourself~\cite{tang2024rethinking} & ECCV'24 & 82.31 & 74.38 & 76.86 & 9.63 \\
    PriViLege~\cite{park2024pretrained} & CVPR'24 & 82.21 & 75.08 & 77.50 & 8.67 \\
    DualPrompt~\cite{wang2022dualprompt} & ECCV'22 & 83.51 & 76.53 & 78.53 & 8.36 \\
    CODA-P~\cite{smith2023coda} & CVPR'23 & 79.61 & 72.97 & 74.63 & 8.34 \\
    LGSP-P~\cite{jiang2025revisiting} & ICCV'25 & 85.72 & 79.72 & 81.39 & 7.00 \\
    \rowcolor{oursbg}
    \ourmethod & Ours & \textbf{89.84} & \textbf{86.15} & \textbf{86.87} & \textbf{4.11} \\
    \bottomrule
  \end{tabularx}
  \end{minipage}%
  \hfill
  \begin{minipage}[t]{0.485\textwidth}
  \vspace{0pt}
  \centering
  \begin{tabularx}{\linewidth}[t]{l l *{4}{C}}
    \multicolumn{6}{c}{\textbf{(b) iNF200}} \\
    \toprule
    \rowcolor{tabhead}
    \textbf{Method} & \textbf{Venue} & $\mathcal{A}_b$ & $\mathcal{A}_{T}$ & $\bar{\mathcal{A}}$ & $\Delta\downarrow$ \\
    \midrule
    Yourself~\cite{tang2024rethinking} & ECCV'24 & 61.9 & 16.1 & 36.97 & 73.99 \\
    Approx.~\cite{wang2024approximation} & ECCV'24 & 66.3 & 36.75 & 48.90 & 44.57 \\
    PriViLege~\cite{park2024pretrained} & CVPR'24 & 63.1 & 48.1 & 55.53 & 23.77 \\
    LGSP-P~\cite{jiang2025revisiting} & ICCV'25 & 67.0 & 48.6 & 57.62 & 27.46 \\
    \rowcolor{oursbg}
    \ourmethod & Ours & \textbf{80.86} & \textbf{65.54} & \textbf{73.51} & \textbf{18.95} \\
    \bottomrule
  \end{tabularx}

  \vspace{0.85em}

  \begin{tabularx}{\linewidth}[t]{l l *{4}{C}}
    \multicolumn{6}{c}{\textbf{(c) FGVC-Aircraft}} \\
    \toprule
    \rowcolor{tabhead}
    \textbf{Method} & \textbf{Venue} & $\mathcal{A}_b$ & $\mathcal{A}_{T}$ & $\bar{\mathcal{A}}$ & $\Delta\downarrow$ \\
    \midrule
    Yourself~\cite{tang2024rethinking} & ECCV'24 & 26.29 & 8.08 & 13.66 & 69.27 \\
    Approx.~\cite{wang2024approximation} & ECCV'24 & 21.67 & 12.97 & 16.62 & 40.15 \\
    PriViLege~\cite{park2024pretrained} & CVPR'24 & 22.75 & 20.04 & 21.16 & 11.91 \\
    LGSP-P~\cite{jiang2025revisiting} & ICCV'25 & 27.67 & 23.87 & 25.82 & 13.73 \\
    \rowcolor{oursbg}
    \ourmethod & Ours & \textbf{48.30} & \textbf{43.06} & \textbf{44.51} & \textbf{10.83} \\
    \bottomrule
  \end{tabularx}
  \end{minipage}
  \label{tab:image_fscil}
\end{table*}

On fine-grained 2D benchmarks (Tab.~\ref{tab:image_fscil}), prompt-tuning baselines face a sharp dilemma: flexible updates invite forgetting, whereas heavily regularised prompt learners such as PriViLege suppress overall accuracy.
While the base adapter supplies a stronger initial representation than competing methods (raising $\mathcal{A}_b$ from 27.67\% to 48.30\% on FGVC-Aircraft), freezing the manifold allows \ourmethod to preserve that lead with the lowest relative drop $\Delta$ on every benchmark.
As task granularity tightens, this stability yields growing gains over the strongest competitor, LGSP-P: \ourmethod reaches 86.15\% $\mathcal{A}_T$ on CUB-200 with only a 4.11\% drop (\textbf{+6.43} over 79.72\%), 65.54\% on iNF200 (\textbf{+16.94} over 48.6\%), and 43.06\% on FGVC-Aircraft (\textbf{+19.19} over 23.87\%).
\ourmethod thus escapes this dilemma by pairing a stationary base-adapted manifold with CorrMem's balanced ridge weights and ProtoMem's stable centroids, without storing any exemplars.

\paragraph{In-domain comparison (3D)}
\begin{table*}[t]
  \centering\small
  \setlength{\tabcolsep}{1.3mm}
  \caption{\textbf{In-domain benchmark comparison.} Performance is evaluated across base-class accuracy ($\mathcal{A}_b$), last-session accuracy ($\mathcal{A}_T$), average sequential accuracy ($\bar{\mathcal{A}}$), and relative performance drop ($\Delta\downarrow$). Best results are highlighted in \textbf{bold}. 
  }
  \vspace{0.2em}
  %
  \begin{tabularx}{\linewidth}{l l *{4}{C} c *{4}{C} c *{4}{C}}
  \toprule
  \multirow{2}{*}{\textbf{Method}} & \multirow{2}{*}{\textbf{Venue}}
  & \multicolumn{4}{c}{\textbf{ModelNet}} && \multicolumn{4}{c}{\textbf{ShapeNet}} && \multicolumn{4}{c}{\textbf{CO3D}} \\
  \cmidrule(lr){3-6}\cmidrule(lr){8-11}\cmidrule(lr){13-16}
  & & $\mathcal{A}_{b}$ & $\mathcal{A}_T$ & $\bar{\mathcal{A}}$ & $\Delta\downarrow$ && $\mathcal{A}_{b}$ & $\mathcal{A}_T$ & $\bar{\mathcal{A}}$ & $\Delta\downarrow$ && $\mathcal{A}_{b}$ & $\mathcal{A}_T$ & $\bar{\mathcal{A}}$ & $\Delta\downarrow$ \\
  \midrule
  FT         & --      & 89.8 & 3.0  & 22.0 & 96.7 && 87.0 & 0.4  & 17.5 & 99.5 && 76.7 & 0.8  & 16.2 & 99.0 \\
  LwF~\cite{li2017learning}        & TPAMI'17 & 89.8 & 3.1  & 28.3 & 96.5 && 87.0 & 1.8  & 29.4 & 97.9 && 76.7 & 1.0  & 17.2 & 98.7 \\
  IL2M~\cite{belouadah2019il2m}       & ICCV'19  & 89.8 & 53.6 & 63.9 & 40.3 && 87.0 & 49.3 & 54.4 & 43.3 && 76.7 & 21.9 & 33.8 & 71.4 \\
  ScaIL~\cite{belouadah2020scail}      & WACV'20  & 89.8 & 56.5 & 67.3 & 37.1 && 87.0 & 45.4 & 54.5 & 47.8 && 76.7 & 27.5 & 38.7 & 64.1 \\
  EEIL~\cite{castro2018end}       & ECCV'18  & 89.8 & 55.6 & 69.6 & 38.1 && 87.0 & 65.8 & 72.2 & 24.4 && 76.7 & 32.8 & 50.9 & 57.2 \\
  FACT~\cite{zhou2022forward}       & CVPR'22  & 90.4 & 65.0 & 77.5 & 28.1 && 87.5 & 62.5 & 71.4 & 28.6 && 77.9 & 46.7 & 59.4 & 40.0 \\
  Semantic~\cite{cheraghian2021semantic}   & CVPR'21  & 91.3 & 64.7 & 76.5 & 29.1 && 87.2 & 63.8 & 71.1 & 26.8 && 78.6 & 42.9 & 58.4 & 45.4 \\
  Microshape~\cite{chowdhury2022few} & ECCV'22  & 93.6 & 67.1 & 79.6 & 28.3 && 87.6 & 72.6 & 79.2 & 17.1 && 78.5 & 47.2 & 60.1 & 39.9 \\
  C3PR~\cite{cheraghian2024canonical}       & ECCV'24  & 91.6 & 70.9 & 78.6 & 22.5 && 88.0 & 74.7 & 78.8 & 15.1 && 81.5 & 53.8 & 64.7 & 34.0 \\
  FLEG~\cite{li2025geometric}       & ICML'25  & \textbf{98.3} & 87.3 & \textbf{93.2} & 11.2 && \textbf{94.3} & 83.0 & 88.9 & 12.0 && 82.1 & 57.3 & 68.2 & 30.2 \\
  \midrule
  \rowcolor{oursbg}
  \ourmethod & Ours & 95.8 & \textbf{91.2} & \textbf{93.2} & \textbf{4.8} && 91.7 & \textbf{88.9} & \textbf{89.8} & \textbf{3.1} && \textbf{82.3} & \textbf{74.8} & \textbf{77.9} & \textbf{9.1} \\
  \bottomrule
  \end{tabularx}
  \label{tab:in_domain_full}
\end{table*}

Moving from 2D images to 3D point clouds (Tab.~\ref{tab:in_domain_full}) exposes the same forgetting bottleneck.
FT and LwF forget nearly all prior classes, ending below 4\% $\mathcal{A}_T$, while C3PR, a recent 3D FSCIL method, still loses 15.1--34.0\% of its base accuracy.
On clean synthetic CAD objects, foundation-model competitors such as FLEG achieve higher initial accuracy ($\mathcal{A}_b$ of 98.3\% \textit{vs.}\ 95.8\% on ModelNet and 94.3\% \textit{vs.}\ 91.7\% on ShapeNet), yet their per-session updates skew the decision boundary once scarce novel categories arrive.
Trading this small margin of synthetic base accuracy for a strictly frozen manifold and balanced, low-variance statistics allows \ourmethod to set a new state of the art across $\mathcal{A}_T$, $\bar{\mathcal{A}}$, and $\Delta$ on every dataset (matching FLEG's $\bar{\mathcal{A}}$ on ModelNet).
\ourmethod reaches 91.2\% $\mathcal{A}_T$ on ModelNet and 88.9\% on ShapeNet (\textbf{+3.9} and \textbf{+5.9} over FLEG), while cutting $\Delta$ from 11.2\% to 4.8\% and from 12.0\% to 3.1\%.
This retention advantage widens on noisy real-world captures in CO3D, where \ourmethod matches FLEG at the base session (82.3\% \textit{vs.}\ 82.1\%) and limits $\Delta$ to 9.1\% against FLEG's 30.2\% collapse, reaching 74.8\% final accuracy \textit{vs.}\ 57.3\% (\textbf{+17.5}), its largest margin over FLEG.

\paragraph{Cross-domain comparison (3D)}
\begin{table*}[t]
  \centering\small
  \setlength{\tabcolsep}{1.5mm}
  \caption{\textbf{Cross-domain benchmark comparison.} Performance is evaluated across base-class accuracy ($\mathcal{A}_b$), last-session accuracy ($\mathcal{A}_T$), average sequential accuracy ($\bar{\mathcal{A}}$), and relative performance drop ($\Delta\downarrow$). Best results are highlighted in \textbf{bold}. 
  }
  \vspace{0.2em}
  %
  \begin{tabularx}{\linewidth}{l l *{4}{C} c *{4}{C} c *{4}{C}}
  \toprule
  \multirow{2}{*}{\textbf{Method}} & \multirow{2}{*}{\textbf{Venue}}
  & \multicolumn{4}{c}{\textbf{\shcod}} && \multicolumn{4}{c}{\textbf{\mnsonn}} && \multicolumn{4}{c}{\textbf{\shsonn}} \\
  \cmidrule(lr){3-6}\cmidrule(lr){8-11}\cmidrule(lr){13-16}
  & & $\mathcal{A}_{b}$ & $\mathcal{A}_T$ & $\bar{\mathcal{A}}$ & $\Delta\downarrow$ && $\mathcal{A}_{b}$ & $\mathcal{A}_T$ & $\bar{\mathcal{A}}$ & $\Delta\downarrow$ && $\mathcal{A}_{b}$ & $\mathcal{A}_T$ & $\bar{\mathcal{A}}$ & $\Delta\downarrow$ \\
  \midrule
  FT         & --        & 81.0 & 1.6  & 10.2 & 98.0 && 88.4 & 1.9  & 25.7 & 97.9 && 81.4 & 0.9  & 31.3 & 98.9 \\
  LwF~\cite{li2017learning}        & TPAMI'17 & 81.0 & 1.9  & 15.3 & 97.7 && 88.4 & 2.5  & 33.1 & 97.2 && 81.4 & 5.9  & 37.3 & 92.8 \\
  IL2M~\cite{belouadah2019il2m}       & ICCV'19  & 81.0 & 30.0 & 38.4 & 63.0 && 88.4 & 52.0 & 62.9 & 41.2 && 81.4 & 45.8 & 56.1 & 43.7 \\
  ScaIL~\cite{belouadah2020scail}      & WACV'20  & 81.0 & 35.2 & 42.6 & 56.5 && 88.4 & 52.9 & 63.4 & 40.2 && 81.4 & 40.0 & 54.3 & 50.9 \\
  EEIL~\cite{castro2018end}       & ECCV'18  & 81.0 & 47.6 & 59.9 & 41.2 && 88.4 & 56.8 & 69.1 & 35.7 && 81.4 & 63.4 & 72.3 & 22.1 \\
  FACT~\cite{zhou2022forward}       & CVPR'22  & 81.4 & 55.9 & 65.4 & 31.3 && 89.1 & 63.5 & 73.4 & 28.7 && 82.3 & 66.8 & 73.4 & 18.8 \\
  Semantic~\cite{cheraghian2021semantic}   & CVPR'21  & 80.6 & 55.2 & 63.2 & 31.5 && 88.5 & 64.2 & 73.6 & 27.5 && 81.3 & 62.9 & 70.0 & 22.6 \\
  Microshape~\cite{chowdhury2022few} & ECCV'22  & 82.6 & 57.1 & 67.8 & 30.9 && 89.3 & 65.1 & 74.0 & 27.1 && 82.5 & 67.1 & 73.9 & 18.7 \\
  C3PR~\cite{cheraghian2024canonical}       & ECCV'24  & 83.6 & 63.2 & 72.0 & 24.4 && 88.3 & 67.8 & 75.6 & 23.2 && 84.5 & 71.9 & 77.4 & 14.9 \\
  FM~\cite{ahmadi2024foundation}         & ACCV'24  & 87.3 & 72.6 & 79.9 & 16.8 && 87.7 & 79.2 & 83.3 & 9.7  && 90.8 & 85.6 & 87.3 & 5.7 \\
  FLEG~\cite{li2025geometric}       & ICML'25  & \textbf{91.7} & 76.8 & 84.0 & 16.2 && 93.8 & 86.8 & 90.0 & 7.5  && 90.9 & 86.3 & 88.4 & 5.1 \\
  \midrule
  \rowcolor{oursbg}
  \ourmethod & Ours & 91.4 & \textbf{82.3} & \textbf{87.1} & \textbf{10.0} && \textbf{94.3} & \textbf{88.7} & \textbf{91.1} & \textbf{5.9} && \textbf{93.1} & \textbf{90.6} & \textbf{91.8} & \textbf{2.7} \\
  \bottomrule
  \end{tabularx}
  \label{tab:cross_domain_full}
\end{table*}

Finally, synthetic-to-real transfer tests whether incremental learners can absorb real-world novel categories without corrupting a synthetic base representation (Tab.~\ref{tab:cross_domain_full}).
Under this severe distributional shift, gradient- and prompt-based tuning overfit the sparse real-world batches and drift from the source manifold, whereas freezing the encoder after base alignment keeps \ourmethod's closed-form statistics anchored across domains.
Consequently, \ourmethod holds the relative drop $\Delta$ at or below 10.0\% across all three transfer protocols.
Most baselines degrade far more under the shift: $\Delta$ exceeds 92\% for FT and LwF and remains 14.9--24.4\% for C3PR.
On the most challenging transfer, \shcod, \ourmethod attains 82.3\% $\mathcal{A}_T$ with a 10.0\% drop, surpassing the strongest competitor, FLEG (76.8\%), by \textbf{+5.5} points.
The same stability holds on both ScanObjectNN transfers: \ourmethod reaches 88.7\% $\mathcal{A}_T$ on \mnsonn ($\Delta=5.9\%$, ahead of FLEG at 86.8\% and FM at 79.2\%) and leads every metric on \shsonn with 90.6\% $\mathcal{A}_T$ (\textbf{+4.3} over FLEG), 91.8\% $\bar{\mathcal{A}}$ (\textbf{+3.4}), and a 2.7\% drop.

\begin{figure}[!t]
\centering
\includegraphics[width=\linewidth]{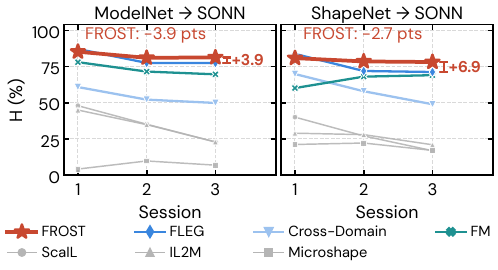}
\caption{Harmonic mean $\mathcal{H}$ (\%) of base and novel accuracy over sessions on \mnsonn (left) and \shsonn (right). Red bracket: gain of \ourmethod over the strongest baseline, FLEG, at the last session; top label: change in \ourmethod's $\mathcal{H}$ from the first to the last session. Higher $\mathcal{H}$ means better balance.}
\label{fig:h_trajectory}
\end{figure}

\paragraph{Harmonic mean analysis}
Fig.~\ref{fig:h_trajectory} tracks the harmonic mean $\mathcal{H}$ of base and novel accuracies across incremental sessions on \mnsonn and \shsonn.
FLEG starts ahead at \emph{session~1}, yet its per-session updates quickly erode that advantage.
\ourmethod, which only adds statistics to frozen memories, dips just 3.9 and 2.7 points over three sessions, overtakes FLEG from \emph{session~2} onward, and leads by 3.9 and 6.9 points at \emph{session~3}.
FM and other baselines trail \ourmethod throughout, with ScaIL and IL2M shedding roughly half their $\mathcal{H}$ on \mnsonn.
Even the replay-based Cross-Domain baseline declines steadily.
Thus, accumulating statistics preserves the base-to-novel balance that per-session updates erode.

\subsection{Ablation Studies}
\label{sec:ablation_studies}

\begin{table*}[t]
  \centering\footnotesize
  \begin{minipage}[b]{0.77\linewidth}
    \centering
    \setlength{\tabcolsep}{0.7mm}
    \caption{Ablation on identical features: last-session harmonic mean $\mathcal{H}$. Balancing (Sec.~\ref{sec:balanced}) removes drowning, and fusing with ProtoMem gives the best $\mathcal{H}$ on six of nine benchmarks. Best in \textbf{bold}.}
    \label{tab:ablation}
    \begin{tabularx}{\linewidth}{l ccc X ccc X ccc}
      \toprule
      & \multicolumn{3}{c}{\textbf{Images}} && \multicolumn{3}{c}{\textbf{In-domain (3D)}} && \multicolumn{3}{c}{\textbf{Cross-domain (3D)}} \\
      \cmidrule(lr){2-4}\cmidrule(lr){6-8}\cmidrule(lr){10-12}
      \multirow{-2}{*}{\textbf{Setting}} & CUB & iNF & Aircraft &  & MN & SN & CO3D &  & MN$\Rightarrow$SONN & SN$\Rightarrow$CO3D & SN$\Rightarrow$SONN \\
      \midrule
      CorrMem (unbalanced) & 81.7 & 14.5 & 27.4 &  & 59.5 & 48.9 & 1.8 &  & 66.5 & 3.6 & 8.7 \\
      CorrMem (balanced) & 85.6 & 60.2 & \textbf{44.2} &  & 82.0 & 83.6 & 63.1 &  & 78.6 & 60.4 & 76.1 \\
      ProtoMem & 85.1 & 62.2 & 37.8 &  & \textbf{85.2} & \textbf{85.9} & 64.5 &  & 80.9 & 60.8 & 77.5 \\
      \rowcolor{oursbg}
      Corr + ProtoMem (\ourmethod) & \textbf{86.1} & \textbf{62.5} & 42.9 &  & 84.9 & 84.6 & \textbf{66.4} &  & \textbf{81.3} & \textbf{62.7} & \textbf{78.1} \\
      \bottomrule
    \end{tabularx}
  \end{minipage}\hfill
  \begin{minipage}[b]{0.2\linewidth}
    \centering
    \setlength{\tabcolsep}{0.7mm}
    \captionsetup{justification=raggedright,singlelinecheck=false}
    \caption{Fixed ($\alpha{=}0.5$) vs.\ calibrated fusion, $\mathcal{A}_T$ (\%). 
    }
    \label{tab:calib}
    \begin{tabular*}{\linewidth}{@{\extracolsep{\fill}}l cc}
      \toprule
      \textbf{Dataset} & \textbf{Fixed} & \textbf{Calib.} \\
      \midrule
      CUB & \textbf{86.2} & 85.3 \\
      Aircraft & \textbf{43.1} & 38.4 \\
      MN & \textbf{91.2} & 89.3 \\
      CO3D & \textbf{74.8} & 70.9 \\
      MN$\Rightarrow$SONN & \textbf{88.7} & 87.6 \\
      SN$\Rightarrow$SONN & \textbf{90.6} & 89.7 \\
      \bottomrule
    \end{tabular*}
  \end{minipage}
\end{table*}

Tab.~\ref{tab:ablation} traces the three bottlenecks of Sec.~\ref{sec:method} on identical frozen features across all nine benchmarks.
\emph{Forgetting} comes first: a linear head trained by gradient descent across sessions, on either the raw or adapted encoder, collapses by the final session and is omitted.
Unbalanced CorrMem eliminates forgetting without exemplars, yet novel classes \emph{drown} beneath base statistics (Eq.~\eqref{eq:drowning}): $\mathcal{H}$ remains competitive only on CUB-200 (81.7) and plummets elsewhere, to 14.5 on iNF200, 1.8 on CO3D, 3.6 on \shcod, and 8.7 on \shsonn.
Class balancing removes this norm bias and boosts $\mathcal{H}$ across every benchmark, with sharp gains on CO3D (1.8 to 63.1), \shcod (3.6 to 60.4), and \shsonn (8.7 to 76.1).
What remains is few-shot \emph{estimation variance}, countered by ProtoMem's stable class means: ProtoMem alone surpasses balanced CorrMem on seven of nine benchmarks and achieves the highest $\mathcal{H}$ on ModelNet (85.2) and ShapeNet (85.9), yet ignores covariance and trails on FGVC-Aircraft (37.8 \textit{vs.}\ 44.2).
Fusing both heads unites their complementary strengths: \ourmethod attains the highest $\mathcal{H}$ on the remaining six benchmarks, stays within 1.3 points of ProtoMem on ModelNet and ShapeNet, and outperforms balanced CorrMem everywhere except FGVC-Aircraft (42.9 \textit{vs.}\ 44.2), where the prototype head is weaker.
Further experimental and ablation studies are in \suppl~(C).

We also examine whether calibrating fusion improves over fixed $\alpha{=}0.5$.
Calibration fits $\alpha$ and a scaling factor for each head's logits on base-class data held out from training.
As Tab.~\ref{tab:calib} shows, it lowers $\mathcal{A}_T$ on these benchmarks: by 0.9 points on CUB-200, 4.7 on FGVC-Aircraft, 1.9 on ModelNet, 3.9 on CO3D, 1.1 on \mnsonn, and 0.9 on \shsonn.
The drops are largest on the hardest benchmarks, FGVC-Aircraft and CO3D.
Held-out base data contain no novel classes, while novel sessions provide too few samples to calibrate scaling reliably.
Fixing $\alpha{=}0.5$ is therefore both simpler and more accurate.
\section{Conclusion}
\label{sec:conclusion}

We introduced \ourmethod, an exemplar-free few-shot class-incremental learning framework that adapts a pretrained encoder once on the base session to capture task-specific features, freezes it to preserve base knowledge, and registers subsequent classes in closed form.
Operating on this stationary manifold, \ourmethod pairs two complementary closed-form memories to resolve three sequential bottlenecks.
First, CorrMem eliminates \emph{forgetting} by accumulating statistics additively without overwriting prior classes, while inverse-frequency class weighting analytically prevents novel categories from \emph{drowning} beneath abundant base classes.
Second, to suppress the remaining few-shot estimation \emph{variance}, ProtoMem anchors each category with a normalised centroid, its score fused with CorrMem's balanced ridge logits via parameter-free fusion.
The outcome is a single modality-agnostic learner that leads few-shot class-incremental learning in both 2D and 3D, even under synthetic-to-real shift, without storing a single exemplar.
These results establish that accumulating statistics on a frozen encoder, rather than optimising weights, provides a simple, scalable foundation for exemplar-free incremental learning across modalities and domain shifts.



{
    \small
    \bibliographystyle{ieeenat_fullname}
    \bibliography{main}

@String(PAMI = {IEEE Trans. Pattern Anal. Mach. Intell.})

@String(CVPR= {IEEE Conf. Comput. Vis. Pattern Recog.})

@String(ICCV= {Int. Conf. Comput. Vis.})

@String(ECCV= {Eur. Conf. Comput. Vis.})

@String(NIPS= {Adv. Neural Inform. Process. Syst.})

@String(BMVC= {Brit. Mach. Vis. Conf.})

@String(TOG= {ACM Trans. Graph.})

@String(ACCV  = {Asian Conf. Comput. Vis.})

@String(ICLR = {Int. Conf. Learn. Represent.})

@String(IJCAI = {IJCAI})

@String(WACV = {IEEE Winter Conf. Appl. Comput. Vis.})

@String(ICML = {Int. Conf. Mach. Learn.})

@String(IROS = {IEEE/RSJ Int. Conf. Intell. Robots Syst.})

@String(ICMR = {ACM Int. Conf. Multimedia Retr.})

@String(ICCVW = {IEEE Int. Conf. Comput. Vis. Workshops})

@inproceedings{belouadah2020scail,
  author    = {Belouadah, Eden and Popescu, Adrian},
  title     = {ScaIL: Classifier Weights Scaling for Class Incremental Learning},
  booktitle = {WACV},
  year      = {2020}
}

@inproceedings{yue2018lidar,
  title={A LiDAR Point Cloud Generator: From a Virtual World to Autonomous Driving},
  author={Yue, Xiangyu and Wu, Bichen and Seshia, Sanjit A and Keutzer, Kurt and Sangiovanni-Vincentelli, Alberto L},
  booktitle={ICMR},
  year={2018}
}

@inproceedings{maturana2015voxnet,
  title={VoxNet: A 3D Convolutional Neural Network for Real-Time Object Recognition},
  author={Maturana, Daniel and Scherer, Sebastian},
  booktitle={IROS},
  year={2015}
}

@inproceedings{qi2017pointnet,
  title={PointNet: Deep Learning on Point Sets for 3D Classification and Segmentation},
  author={Qi, Charles R and Su, Hao and Mo, Kaichun and Guibas, Leonidas J},
  booktitle={CVPR},
  year={2017}
}

@inproceedings{qi2017pointnetpp,
  title={PointNet++: Deep Hierarchical Feature Learning on Point Sets in a Metric Space},
  author={Qi, Charles Ruizhongtai and Yi, Li and Su, Hao and Guibas, Leonidas J},
  booktitle={NIPS},
  year={2017}
}

@inproceedings{wu2019pointconv,
  author={Wu, Wenxuan and Qi, Zhongang and Fuxin, Li},
  title={{PointConv}: Deep Convolutional Networks on 3D Point Clouds},
  booktitle={CVPR},
  year={2019}
}

@inproceedings{li2018pointcnn,
  author={Li, Yangyan and Bu, Rui and Sun, Mingchao and Wu, Wei and Di, Xinhan and Chen, Baoquan},
  title={PointCNN: Convolution on X-Transformed Points},
  booktitle={NIPS},
  year={2018}
}

@article{wang2019dynamic,
  title={Dynamic Graph CNN for Learning on Point Clouds},
  author={Wang, Yue and Sun, Yongbin and Liu, Ziwei and Sarma, Sanjay E and Bronstein, Michael M and Solomon, Justin M},
  journal={TOG},
  volume={38},
  number={5},
  pages={146:1--146:12},
  year={2019}
}

@inproceedings{rebuffi2017icarl,
  author = {Rebuffi, Sylvestre Alvise and Kolesnikov, Alexander and Sperl, Georg and Lampert, Christoph H.},
  booktitle = {CVPR},
  title = {iCaRL: Incremental Classifier and Representation Learning},
  year = {2017}
}

@inproceedings{castro2018end,
  title = {End-to-End Incremental Learning},
  author = {Castro, Francisco M and Mar{\'\i}n-Jim{\'e}nez, Manuel J and Guil, Nicol{\'a}s and Schmid, Cordelia and Alahari, Karteek},
  booktitle = {ECCV},
  year = {2018}
}

@inproceedings{su2015multi,
  title={Multi-View Convolutional Neural Networks for 3D Shape Recognition},
  author={Su, Hang and Maji, Subhransu and Kalogerakis, Evangelos and Learned-Miller, Erik},
  booktitle={ICCV},
  pages={945--953},
  year={2015}
}

@inproceedings{masci2015geodesic,
  title={Geodesic Convolutional Neural Networks on Riemannian Manifolds},
  author={Masci, Jonathan and Boscaini, Davide and Bronstein, Michael and Vandergheynst, Pierre},
  booktitle={ICCVW},
  pages={37--45},
  year={2015}
}

@article{chang2015shapenet,
  title = {ShapeNet: An Information-Rich 3D Model Repository},
  author = {Chang, Angel X and Funkhouser, Thomas and Guibas, Leonidas and Hanrahan, Pat and Huang, Qixing and Li, Zimo and Savarese, Silvio and Savva, Manolis and Song, Shuran and Su, Hao and others},
  journal = {arXiv:1512.03012},
  year = {2015}
}

@inproceedings{reizenstein2021common,
  author = {Reizenstein, Jeremy and Shapovalov, Roman and Henzler, Philipp and Sbordone, Luca and Labatut, Patrick and Novotny, David},
  booktitle = {ICCV},
  title = {Common Objects in 3D: Large-Scale Learning and Evaluation of Real-Life 3D Category Reconstruction},
  year = {2021}
}

@inproceedings{tao2020few,
  title={Few-Shot Class-Incremental Learning},
  author={Tao, Xiaoyu and Hong, Xiaopeng and Chang, Xinyuan and Dong, Songlin and Wei, Xing and Gong, Yihong},
  booktitle={CVPR},
  year={2020}
}

@inproceedings{cheraghian2021semantic,
  title={Semantic-Aware Knowledge Distillation for Few-Shot Class-Incremental Learning},
  author={Cheraghian, Ali and Rahman, Shafin and Fang, Pengfei and Roy, Soumava Kumar and Petersson, Lars and Harandi, Mehrtash},
  booktitle={CVPR},
  year={2021}
}

@inproceedings{deng2009imagenet,
  title={Imagenet: A Large-Scale Hierarchical Image Database},
  author={Deng, Jia and Dong, Wei and Socher, Richard and Li, Li-Jia and Li, Kai and Fei-Fei, Li},
  booktitle={CVPR},
  year={2009}
}

@inproceedings{cheraghian2021synthesized,
  title={Synthesized Feature Based Few-Shot Class-Incremental Learning on a Mixture of Subspaces},
  author={Cheraghian, Ali and Rahman, Shafin and Ramasinghe, Sameera and Fang, Pengfei and Simon, Christian and Petersson, Lars and Harandi, Mehrtash},
  booktitle={ICCV},
  year={2021}
}

@inproceedings{zhou2022forward,
  title={Forward Compatible Few-Shot Class-Incremental Learning},
  author={Zhou, Da-Wei and Wang, Fu-Yun and Ye, Han-Jia and Ma, Liang and Pu, Shiliang and Zhan, De-Chuan},
  booktitle={CVPR},
  year={2022}
}

@inproceedings{zhang2021few,
    author = {Zhang, Chi and Song, Nan and Lin, Guosheng and Zheng, Yun and Pan, Pan and Xu, Yinghui},
    title = {Few-Shot Incremental Learning with Continually Evolved Classifiers},
    booktitle = {CVPR},
    year = {2021}
}

@article{dosovitskiy2021an,
  author = {Dosovitskiy, Alexey and Beyer, Lucas and Kolesnikov, Alexander and Weissenborn, Dirk and Zhai, Xiaohua and Unterthiner, Thomas and Dehghani, Mostafa and Minderer, Matthias and Heigold, Georg and Gelly, Sylvain and Uszkoreit, Jakob and Houlsby, Neil},
  title = {An Image is Worth 16x16 Words: Transformers for Image Recognition at Scale},
  journal = {ICLR},
  year = {2021}
}

@inproceedings{tan2024cross,
  author = {Tan, Yuwen and Xiang, Xiang},
  title = {Cross-Domain Few-Shot Incremental Learning for Point-Cloud Recognition},
  booktitle = {WACV},
  month = {January},
  year = {2024},
  pages = {2307-2316}
}

@article{awais2023foundational,
  author = {Awais, Muhammad and Naseer, Muzammal and Khan, Salman and Anwer, Rao Muhammad and Cholakkal, Hisham and Shah, Mubarak and Yang, Ming-Hsuan and Khan, Fahad Shahbaz},
  title = {Foundation Models Defining a New Era in Vision: A Survey and Outlook},
  journal = {TPAMI},
  volume = {47},
  number = {4},
  pages = {2245--2264},
  year = {2025}
}

@inproceedings{wu20153d,
  author = {Wu, Zhirong and Song, Shuran and Khosla, Aditya and Yu, Fisher and Zhang, Linguang and Tang, Xiaoou and Xiao, Jianxiong},
  title = {3D ShapeNets: A Deep Representation for Volumetric Shapes},
  booktitle = {CVPR},
  pages = {1912--1920},
  year = {2015}
}

@inproceedings{uy2019revisiting,
  author = {Uy, Mikaela Angelina and Pham, Quang-Hieu and Hua, Binh-Son and Nguyen, Thanh and Yeung, Sai-Kit},
  title = {Revisiting Point Cloud Classification: A New Benchmark Dataset and Classification Model on Real-World Data},
  booktitle = {ICCV},
  pages = {1588--1597},
  year = {2019}
}

@inproceedings{chowdhury2022few,
  author = {Chowdhury, Townim and Cheraghian, Ali and Ramasinghe, Sameera and Ahmadi, Sahar and Saberi, Morteza and Rahman, Shafin},
  title = {Few-Shot Class-Incremental Learning for 3D Point Cloud Objects},
  booktitle = {ECCV},
  pages = {204--220},
  year = {2022},
  organization = {Springer}
}

@inproceedings{zhou2024uni3d,
  author = {Zhou, Junsheng and Wang, Jinsheng and Ma, Baorui and Liu, Yu-Shen and Huang, Tiejun and Wang, Xinlong},
  title = {Uni3D: Exploring Unified 3D Representation at Scale},
  booktitle = {ICLR},
  year = {2024}
}

@article{li2017learning,
  author = {Li, Zhizhong and Hoiem, Derek},
  title = {Learning Without Forgetting},
  journal = {PAMI},
  volume = {40},
  number = {12},
  pages = {2935--2947},
  year = {2018},
  publisher = {IEEE}
}

@inproceedings{belouadah2019il2m,
  author = {Belouadah, Eden and Popescu, Adrian},
  title = {{IL2M}: Class Incremental Learning with Dual Memory},
  booktitle = {ICCV},
  pages = {583--592},
  year = {2019}
}

@article{xiao2024survey,
  title={A survey of label-efficient deep learning for 3D point clouds},
  author={Xiao, Aoran and Zhang, Xiaoqin and Shao, Ling and Lu, Shijian},
  journal={TPAMI},
  volume={46},
  number={12},
  pages={9139--9160},
  year={2024},
  publisher={IEEE}
}

@article{masana2022class,
  title={Class-incremental learning: survey and performance evaluation on image classification},
  author={Masana, Marc and Liu, Xialei and Twardowski, Bart{\l}omiej and Menta, Mikel and Bagdanov, Andrew D and Van De Weijer, Joost},
  journal={TPAMI},
  volume={45},
  number={5},
  pages={5513--5533},
  year={2023},
  publisher={IEEE}
}

@inproceedings{radford2021learning,
  author = {Alec Radford and Jong Wook Kim and Chris Hallacy and Aditya Ramesh and Gabriel Goh and Sandhini Agarwal and Girish Sastry and Amanda Askell and Pamela Mishkin and Jack Clark and Gretchen Krueger and Ilya Sutskever},
  title = {Learning Transferable Visual Models From Natural Language Supervision},
  booktitle = {ICML},
  year = {2021},
}

@inproceedings{cheraghian2024canonical,
  author = {Cheraghian, Ali and Hayder, Zeeshan and Ramasinghe, Sameera and Rahman, Shafin and Jafaryahya, Javad and Petersson, Lars and Harandi, Mehrtash},
  title = {Canonical Shape Projection is All You Need for 3D Few-Shot Class Incremental Learning},
  booktitle = {ECCV},
  year = {2024}
}

@inproceedings{ahmadi2024foundation,
  title={Foundation model-powered 3d few-shot class incremental learning via training-free adaptor},
  author={Ahmadi, Sahar and Cheraghian, Ali and Saberi, Morteza and Abir, Md Towsif and Dastmalchi, Hamidreza and Hussain, Farookh and Rahman, Shafin},
  booktitle={ACCV},
  pages={2282--2299},
  year={2024}
}

@inproceedings{li2025geometric,
  title = 	 {Geometric Feature Embedding for Effective 3{D} Few-Shot Class Incremental Learning},
  author =       {Li, Xiangqi and Huang, Libo and An, Zhulin and Feng, Weilun and Yang, Chuanguang and Diao, Boyu and Wang, Fei and Xu, Yongjun},
  booktitle = 	 {ICML},
  pages = 	 {34674--34687},
  year = 	 {2025},
  volume = 	 {267},
  publisher = {PMLR},
 }

@inproceedings{rahimi2007random,
  title={Random Features for Large-Scale Kernel Machines},
  author={Rahimi, Ali and Recht, Benjamin},
  booktitle={NIPS},
  volume={20},
  year={2007}
}

@article{mcdonnell2023ranpac,
  title={Ranpac: Random projections and pre-trained models for continual learning},
  author={McDonnell, Mark D and Gong, Dong and Parvaneh, Amin and Abbasnejad, Ehsan and Van den Hengel, Anton},
  journal={NIPS},
  volume={36},
  pages={12022--12053},
  year={2023}
}

@article{hoerl1970ridge,
  title={Ridge Regression: Biased Estimation for Nonorthogonal Problems},
  author={Hoerl, Arthur E. and Kennard, Robert W.},
  journal={Technometrics},
  volume={12},
  number={1},
  pages={55--67},
  year={1970}
}

@inproceedings{thengane2025climb3d,
  title={{CLIMB-3D}: Class-Incremental Imbalanced {3D} Instance Segmentation},
  author={Thengane, Vishal and Lahoud, Jean and Cholakkal, Hisham and Anwer, Rao Muhammad and Yin, Lu and Zhu, Xiatian and Khan, Salman},
  booktitle={BMVC},
  year={2025}
}

@article{thengane2025foundational,
  title={Foundational models for 3d point clouds: A survey and outlook},
  author={Thengane, Vishal and Zhu, Xiatian and Bouzerdoum, Salim and Phung, Son Lam and Li, Yunpeng},
  journal={arXiv:2501.18594},
  year={2025}
}

@inproceedings{wu2024ptv3,
  title={Point transformer v3: Simpler faster stronger},
  author={Wu, Xiaoyang and Jiang, Li and Wang, Peng-Shuai and Liu, Zhijian and Liu, Xihui and Qiao, Yu and Ouyang, Wanli and He, Tong and Zhao, Hengshuang},
  booktitle={CVPR},
  pages={4840--4851},
  year={2024}
}

@inproceedings{zhao2021ptv1,
  title={Point transformer},
  author={Zhao, Hengshuang and Jiang, Li and Jia, Jiaya and Torr, Philip HS and Koltun, Vladlen},
  booktitle={ICCV},
  pages={16259--16268},
  year={2021}
}

@techreport{wah2011caltech,
  title={The Caltech-UCSD Birds-200-2011 Dataset},
  author={Wah, Catherine and Branson, Steve and Welinder, Peter and Perona, Pietro and Belongie, Serge},
  institution={California Institute of Technology},
  number={CNS-TR-2011-001},
  year={2011}
}

@inproceedings{van2018inaturalist,
  title={The {iNaturalist} species classification and detection dataset},
  author={Van Horn, Grant and Mac Aodha, Oisin and Song, Yang and Cui, Yin and Sun, Chen and Shepard, Alex and Adam, Hartwig and Perona, Pietro and Belongie, Serge},
  booktitle={CVPR},
  pages={8769--8778},
  year={2018},
  organization={IEEE}
}

@article{maji2013fine,
  title={Fine-grained visual classification of aircraft},
  author={Maji, Subhransu and Rahtu, Esa and Kannala, Juho and Blaschko, Matthew and Vedaldi, Andrea},
  journal={arXiv preprint arXiv:1306.5151},
  year={2013}
}

@inproceedings{jiang2025revisiting,
  title={Revisiting pool-based prompt learning for few-shot class-incremental learning},
  author={Jiang, Yongwei and Zou, Yixiong and Li, Yuhua and Li, Ruixuan},
  booktitle={ICCV},
  pages={1303--1313},
  year={2025}
}

@inproceedings{akyurek2022subspace,
  title={Subspace Regularizers for Few-Shot Class Incremental Learning},
  author={Aky{\"u}rek, Afra Feyza and Aky{\"u}rek, Ekin and Wijaya, Derry Tanti and Andreas, Jacob},
  booktitle={ICLR},
  year={2022}
}

@article{huang2024prompt,
  title={Learning Prompt with Distribution-Based Feature Replay for Few-Shot Class-Incremental Learning},
  author={Huang, Zitong and Chen, Ze and Chen, Zhixing and Zhou, Erjin and Xu, Xinxing and Goh, Rick Siow Mong and Liu, Yong and Zuo, Wangmeng and Feng, Chunmei},
  journal={arXiv preprint arXiv:2401.01598},
  year={2024}
}

@article{yoon2023prompt,
  title={Image-Object-Specific Prompt Learning for Few-Shot Class-Incremental Learning},
  author={Yoon, In-Ug and Choi, Tae-Min and Lee, Sun-Kyung and Kim, Young-Min and Kim, Jong-Hwan},
  journal={arXiv preprint arXiv:2309.02833},
  year={2023}
}

@inproceedings{tang2024rethinking,
  title={Rethinking Few-shot Class-incremental Learning: Learning from Yourself},
  author={Tang, Yu-Ming and Peng, Yi-Xing and Meng, Jingke and Zheng, Wei-Shi},
  booktitle={ECCV},
  year={2024}
}

@inproceedings{wang2024approximation,
  title={On the Approximation Risk of Few-Shot Class-Incremental Learning},
  author={Wang, Xuan and Ji, Zhong and Liu, Xiyao and Pang, Yanwei and Han, Jungong},
  booktitle={ECCV},
  year={2024}
}

@inproceedings{park2024pretrained,
  title={Pre-trained Vision and Language Transformers Are Few-Shot Incremental Learners},
  author={Park, Keon-Hee and Song, Kyungwoo and Park, Gyeong-Moon},
  booktitle={CVPR},
  year={2024}
}

@inproceedings{yang2023neural,
  title={Neural Collapse Inspired Feature-Classifier Alignment for Few-Shot Class-Incremental Learning},
  author={Yang, Yibo and Yuan, Haobo and Li, Xiangtai and Lin, Zhouchen and Torr, Philip and Tao, Dacheng},
  booktitle={ICLR},
  year={2023}
}

@article{zou2022margin,
  title={Margin-based few-shot class-incremental learning with class-level overfitting mitigation},
  author={Zou, Yixiong and Zhang, Shanghang and Li, Yuhua and Li, Ruixuan},
  journal={NIPS},
  volume={35},
  pages={27267--27279},
  year={2022}
}

@inproceedings{zhu2021self,
  title={Self-Promoted Prototype Refinement for Few-Shot Class-Incremental Learning},
  author={Zhu, Kai and Cao, Yang and Zhai, Wei and Cheng, Jie and Zha, Zheng-Jun},
  booktitle={CVPR},
  year={2021}
}

@inproceedings{wang2022foster,
  title={FOSTER: Feature Boosting and Compression for Class-Incremental Learning},
  author={Wang, Fu-Yun and Zhou, Da-Wei and Ye, Han-Jia and Zhan, De-Chuan},
  booktitle={ECCV},
  year={2022}
}

@inproceedings{wang2023prototype,
  title={Few-Shot Class-Incremental Learning via Training-Free Prototype Calibration},
  author={Wang, Qi-Wei and Zhou, Da-Wei and Zhang, Yi-Kai and Zhan, De-Chuan and Ye, Han-Jia},
  booktitle={NeurIPS},
  year={2023}
}

@inproceedings{zhou2024delve,
  title={Delve into base-novel confusion: Redundancy exploration for few-shot class-incremental learning},
  author={Zhou, Haichen and Zou, Yixiong and Li, Ruixuan and Li, Yuhua and Xiao, Kui},
  booktitle={IJCAI},
  year={2024}
}

@inproceedings{zou2024compositional,
  title={Compositional few-shot class-incremental learning},
  author={Zou, Yixiong and Zhang, Shanghang and Zhou, Haichen and Li, Yuhua and Li, Ruixuan},
  booktitle={ICML},
  pages={62964--62977},
  year={2024}
}

@inproceedings{kim2023warping,
  title={Warping the Space: Weight Space Rotation for Class-Incremental Few-Shot Learning},
  author={Kim, Do-Yeon and Han, Dong-Jun and Seo, Jun and Moon, Jaekyun},
  booktitle={ICLR},
  year={2023}
}

@inproceedings{kang2023soft,
  title={On the Soft-Subnetwork for Few-shot Class Incremental Learning},
  author={Kang, Haeyong and Yoon, Jaehong and Madjid, Sultan Rizky Hikmawan and Hwang, Sung Ju and Yoo, Chang D.},
  booktitle={ICLR},
  year={2023}
}

@inproceedings{wang2022learning,
  title={Learning to Prompt for Continual Learning},
  author={Wang, Zifeng and Zhang, Zizhao and Lee, Chen-Yu and Zhang, Han and Sun, Ruoxi and Ren, Xiaoqi and Su, Guolong and Perot, Vincent and Dy, Jennifer and Pfister, Tomas},
  booktitle={CVPR},
  pages={139--149},
  year={2022}
}

@inproceedings{wang2022dualprompt,
  title={DualPrompt: Complementary Prompting for Rehearsal-free Continual Learning},
  author={Wang, Zifeng and Zhang, Zizhao and Ebrahimi, Sayna and Sun, Ruoxi and Zhang, Han and Lee, Chen-Yu and Ren, Xiaoqi and Su, Guolong and Perot, Vincent and Dy, Jennifer and Pfister, Tomas},
  booktitle={ECCV},
  year={2022}
}

@inproceedings{smith2023coda,
  title={CODA-Prompt: COntinual Decomposed Attention-based Prompting for Rehearsal-Free Continual Learning},
  author={Smith, James Seale and Karlinsky, Leonid and Gutta, Vyshnavi and Cascante-Bonilla, Paola and Kim, Donghyun and Arbelle, Assaf and Panda, Rameswar and Feris, Rogerio and Kira, Zsolt},
  booktitle={CVPR},
  pages={11909--11919},
  year={2023}
}

@article{fang2024air,
  title={{AIR}: Analytic Imbalance Rectifier for Continual Learning},
  author={Fang, Di and Zhu, Yinan and Lin, Zhiping and Chen, Cen and Zeng, Ziqian and Zhuang, Huiping},
  journal={arXiv preprint arXiv:2408.10349},
  year={2024}
}

@inproceedings{zhuang2022acil,
  title={{ACIL}: Analytic Class-Incremental Learning with Absolute Memorization and Privacy Protection},
  author={Zhuang, Huiping and Weng, Zhenyu and Wei, Hongxin and Xie, Renchunzi and Toh, Kar-Ann and Lin, Zhiping},
  booktitle={Advances in Neural Information Processing Systems},
  year={2022}
}

@inproceedings{zhuang2023gkeal,
  title={{GKEAL}: Gaussian Kernel Embedded Analytic Learning for Few-Shot Class Incremental Task},
  author={Zhuang, Huiping and Weng, Zhenyu and He, Run and Lin, Zhiping and Zeng, Ziqian},
  booktitle={Proceedings of the IEEE/CVF Conference on Computer Vision and Pattern Recognition},
  year={2023}
}

@inproceedings{cui2019class,
  title={Class-Balanced Loss Based on Effective Number of Samples},
  author={Cui, Yin and Jia, Menglin and Lin, Tsung-Yi and Song, Yang and Belongie, Serge},
  booktitle={Proceedings of the IEEE/CVF Conference on Computer Vision and Pattern Recognition},
  year={2019}
}

@inproceedings{chen2022adaptformer,
  title={{AdaptFormer}: Adapting Vision Transformers for Scalable Visual Recognition},
  author={Chen, Shoufa and Ge, Chongjian and Tong, Zhan and Wang, Jiangliu and Song, Yibing and Wang, Jue and Luo, Ping},
  booktitle={Advances in Neural Information Processing Systems},
  year={2022}
}
}

\maketitlesupplementary
\appendix
\setcounter{table}{5}\setcounter{figure}{3}\setcounter{equation}{10}

\noindent
This supplement extends the main paper with complete experimental protocols, modality-agnostic implementation details, full session-wise trajectories, and additional ablations for \ourmethod.
\Cref{sec:app_splits} details the 2D and 3D incremental benchmarks evaluated in Sec.~4 of the main paper.
\Cref{sec:abl_impl} specifies the shared dual-memory configuration across ViT-B/16 and Uni3D-Base, covering the frozen base adapter, class-balanced CorrMem statistics, and ProtoMem fusion.
\Cref{sec:app_results} expands the summary 3D metrics of Sec.~4 of the main paper into full session-by-session trajectories across three in-domain and three cross-domain benchmarks, and reports the identical-feature ablation, the bias-versus-variance evidence behind Sec.~3.4 of the main paper, the frozen-versus-adapted encoder comparison, and full hyperparameter sweeps over the fusion weight $\alpha$, adapter bottleneck width $d'$, and random projection dimension $V$.

\section{Dataset and Split}
\label{sec:app_splits}
\begin{table*}[t]
  \centering\small
  \setlength{\tabcolsep}{2.2mm}
  \caption{Dataset splits used in Sec.~4. Image schedules follow the non-replay protocol of~\citet{jiang2025revisiting}, where $N$w-$K$s denotes $N$-way $K$-shot and novel classes arrive over 10 incremental sessions. Point-cloud base\,/\,novel class counts and 5-shot session schedules follow~\citet{chowdhury2022few}.}
  \vspace{0.2em}
  \begin{tabularx}{\linewidth}{l l >{\hsize=1.3\hsize}L >{\hsize=0.7\hsize}C >{\hsize=1.0\hsize}C}
  \toprule
  \textbf{Modality} & \textbf{Protocol} & \textbf{Dataset} & \textbf{Base} & \textbf{Novel} \\
  \midrule
  Image & Fine-grained & CUB-200 (birds; 11{,}788 images) & 100w-30s & $10{\times}$(10w-5s) \\
  Image & Fine-grained & iNF200 (fungi; 10{,}000 images) & 100w-50s & $10{\times}$(10w-5s) \\
  Image & Fine-grained & FGVC-Aircraft (10{,}000 images) & 50w-30s & $10{\times}$(5w-5s) \\
  \midrule
  Point cloud & In-domain & ModelNet40 & 20 classes & 20 classes (4 sessions) \\
  Point cloud & In-domain & ShapeNet & 20 classes & 30 classes (6 sessions) \\
  Point cloud & In-domain & CO3D & 25 classes & 25 classes (5 sessions) \\
  Point cloud & Cross-domain & \mnsonn & 26 classes & 11 classes (3 sessions) \\
  Point cloud & Cross-domain & \shsonn & 44 classes & 15 classes (3 sessions) \\
  Point cloud & Cross-domain & \shcod & 15 classes & 50 classes (10 sessions) \\
  \bottomrule
  \end{tabularx}
  \label{tab:dataset_splits}
\end{table*}

Tab.~\ref{tab:dataset_splits} summarises every incremental protocol evaluated in Sec.~4 of the main paper.
For 2D image benchmarks, we follow the non-replay protocol of~\citet{jiang2025revisiting}: CUB-200 starts with a 100-way 30-shot base session followed by ten 10-way 5-shot novel sessions; iNF200 uses a 100-way 50-shot base session with the same novel schedule; and FGVC-Aircraft starts with a 50-way 30-shot base session followed by ten 5-way 5-shot novel sessions.
For 3D point clouds, in-domain benchmarks draw all sessions from a single unified distribution, whereas cross-domain benchmarks impose a synthetic-to-real shift by transferring a synthetic base session to real-scan novel classes~\citep{chowdhury2022few}.
We select these three fine-grained 2D datasets to ensure a contamination-free evaluation, avoiding the class overlap with ImageNet-21K pretraining that compromises CIFAR and miniImageNet.
Unless noted otherwise, all results reflect our exemplar-free architecture with balanced CorrMem statistics (Sec.~3.3).

\section{Implementation Details}
\label{sec:abl_impl}
\begin{table*}[t]
  \centering\small
  \setlength{\tabcolsep}{4mm}
  \caption{Implementation details for image (2D) and point-cloud (3D) experiments.}
  \vspace{0.2em}
  \begin{tabularx}{\linewidth}{@{}l L L@{}}
  \toprule
  \textbf{Setting} & \textbf{Images (2D)} & \textbf{Point clouds (3D)} \\
  \midrule
  Encoder & ViT-B/16 (ImageNet-21K) & Uni3D-Base~\citep{zhou2024uni3d} \\
  Protocol & Non-replay of~\citet{jiang2025revisiting} & Splits of~\citet{chowdhury2022few} \\
  Input & $224{\times}224$ & FPS, $M{=}1024$ points \\
  Shot budget & $K{=}5$ & $K{=}5$ \\
  Adapter $\phi$ & Base session only, then frozen & Base session only, then frozen \\
  Bottleneck width $d'$ & $64$ & $64$ \\
  Adapter epochs & $100$ (CUB/iNF), $120$ (Aircraft) & $10$ \\
  Batch size & $48$ & $8$ \\
  Optimiser & SGD & SGD \\
  Learning rate & $1{\times}10^{-2}$ & $1{\times}10^{-3}$ \\
  Weight decay & $5{\times}10^{-4}$ & $1{\times}10^{-4}$ \\
  \midrule
  CorrMem lift $V$ & $2000$ & $2000$ \\
  Sample weights & $w_i{=}1/N_{y_i}$ & $w_i{=}1/N_{y_i}$ \\
  Ridge penalty $\lambda$ & Once on $20\%$ base hold-out & Once on $20\%$ base hold-out \\
  Fusion weight $\alpha$ & $0.5$ & $0.5$ \\
  \bottomrule
  \end{tabularx}
  \label{tab:impl_details}
\end{table*}

Tab.~\ref{tab:impl_details} compares our 2D and 3D configurations side by side.
Both modalities share an identical dual-memory architecture: a base-trained adapter of bottleneck width $d'{=}64$ defining the frozen manifold $f^{\prime}_{\theta}$; CorrMem with a random feature projection of dimension $V{=}2000$, class-balanced sample weights $w_i{=}1/N_{y_i}$, and a ridge penalty $\lambda$ tuned exclusively on a $20\%$ base hold-out; ProtoMem storing $\ell_2$-normalised class centroids; and a fixed fusion weight $\alpha{=}0.5$ requiring no per-task tuning.
During novel sessions, \ourmethod requires no exemplar storage, prompt tuning, or incremental gradient updates.
Instead, it updates CorrMem via exact closed-form accumulation and appends new ProtoMem centroids directly.
The two pipelines differ only in their front-end backbones: ViT-B/16 processing $224{\times}224$ images under the non-replay protocol of~\citet{jiang2025revisiting}, versus Uni3D-Base processing $M{=}1024$ farthest-point-sampled points under the protocols of~\citet{chowdhury2022few}.
Novel classes are registered without prompt tuning or replay buffers, via closed-form CorrMem updates and ProtoMem centroid appends.
Tab.~\ref{tab:frozen} (\Cref{sec:abl_full}) separates the contribution of the base adapter from that of the dual-memory readout.

\section{Additional Experimental Results}
\label{sec:app_results}

\subsection{Full Session-Wise Results for 3D}
\label{sec:app_session}

Tabs.~\ref{tab:abl_indomain} and~\ref{tab:abl_xdomain} expand the summary results of Sec.~4 of the main paper into full session-by-session trajectories, exposing three distinct failure modes across baselines.
Naive fine-tuning and LwF suffer rapid representation collapse within one to three novel sessions on every benchmark.
Replay-based methods (IL2M, ScaIL, EEIL) only delay this collapse, ultimately losing tens of percentage points.
Foundational 3D adapters start stronger, yet FLEG peaks early and degrades steadily as novel classes accumulate.
\begin{table*}[t]
  \centering\footnotesize
  \setlength{\tabcolsep}{1.0mm}
  \caption{Session-wise accuracy on in-domain protocols (ModelNet, ShapeNet, CO3D). $\mathcal{A}_b$ is base-session accuracy; $\mathcal{A}_t$ is accuracy after novel session $t$; $\Delta\downarrow$ is the relative drop. Best results are in \textbf{bold}.}
  \vspace{0.2em}
  \resizebox{\linewidth}{!}{%
  \begin{tabular}{l|rrrrr r|rrrrrrr r|rrrrrr r}
  \toprule
  \multirow{2}{*}{\textbf{Method}}
  & \multicolumn{6}{c|}{\textbf{ModelNet}}
  & \multicolumn{8}{c|}{\textbf{ShapeNet}}
  & \multicolumn{7}{c}{\textbf{CO3D}} \\
  \cmidrule(lr){2-7}\cmidrule(lr){8-15}\cmidrule(lr){16-22}
  & $\mathcal{A}_{b}$ & $\mathcal{A}_1$ & $\mathcal{A}_2$ & $\mathcal{A}_3$ & $\mathcal{A}_4$ & $\Delta$$\downarrow$
  & $\mathcal{A}_{b}$ & $\mathcal{A}_1$ & $\mathcal{A}_2$ & $\mathcal{A}_3$ & $\mathcal{A}_4$ & $\mathcal{A}_5$ & $\mathcal{A}_6$ & $\Delta$$\downarrow$
  & $\mathcal{A}_{b}$ & $\mathcal{A}_1$ & $\mathcal{A}_2$ & $\mathcal{A}_3$ & $\mathcal{A}_4$ & $\mathcal{A}_5$ & $\Delta$$\downarrow$ \\
  \midrule
  FT         & 89.8 & 9.7  & 4.3  & 3.3  & 3.0  & 96.7 & 87.0 & 25.7 & 6.8  & 1.3  & 0.9  & 0.6  & 0.4  & 99.5 & 76.7 & 11.2 & 3.6  & 3.2  & 1.8  & 0.8  & 99.0 \\
  \midrule
  LwF        & 89.8 & 36.0 & 9.1  & 3.6  & 3.1  & 96.5 & 87.0 & 60.8 & 33.5 & 15.9 & 3.8  & 3.1  & 1.8  & 97.9 & 76.7 & 14.7 & 4.7  & 3.5  & 2.3  & 1.0  & 98.7 \\
  IL2M       & 89.8 & 65.5 & 58.4 & 52.3 & 53.6 & 40.3 & 87.0 & 58.6 & 45.7 & 40.7 & 50.1 & 49.4 & 49.3 & 43.3 & 76.7 & 31.5 & 27.7 & 18.1 & 27.1 & 21.9 & 71.4 \\
  ScaIL      & 89.8 & 66.8 & 64.5 & 58.7 & 56.5 & 37.1 & 87.0 & 56.6 & 51.8 & 44.3 & 50.3 & 46.3 & 45.4 & 47.8 & 76.7 & 39.5 & 34.1 & 24.1 & 30.1 & 27.5 & 64.1 \\
  EEIL       & 89.8 & 75.4 & 67.2 & 60.1 & 55.6 & 38.1 & 87.0 & 77.7 & 73.2 & 69.3 & 66.4 & 65.9 & 65.8 & 24.4 & 76.7 & 61.4 & 52.4 & 42.8 & 39.5 & 32.8 & 57.2 \\
  FACT       & 90.4 & 81.3 & 77.1 & 73.5 & 65.0 & 28.1 & 87.5 & 75.3 & 71.4 & 69.9 & 67.5 & 65.7 & 62.5 & 28.6 & 77.9 & 67.1 & 59.7 & 54.8 & 50.2 & 46.7 & 40.0 \\
  Semantic   & 91.3 & 82.2 & 74.3 & 70.0 & 64.7 & 29.1 & 87.2 & 74.9 & 68.1 & 69.0 & 68.1 & 66.9 & 63.8 & 26.8 & 78.6 & 66.9 & 59.2 & 53.6 & 49.1 & 42.9 & 45.4 \\
  Microshape & 93.6 & 83.1 & 78.2 & 75.8 & 67.1 & 28.3 & 87.6 & 83.2 & 81.5 & 79.0 & 76.8 & 73.5 & 72.6 & 17.1 & 78.5 & 67.3 & 60.1 & 56.1 & 51.4 & 47.2 & 39.9 \\
  C3PR       & 91.6 & 82.3 & 75.8 & 72.2 & 70.9 & 22.5 & 88.0 & 81.6 & 77.8 & 76.7 & 76.9 & 76.2 & 74.7 & 15.1 & 81.5 & 69.4 & 66.5 & 63.0 & 54.2 & 53.8 & 34.0 \\
  FLEG       & \textbf{98.3} & \textbf{95.5} & \textbf{93.5} & 91.4 & 87.3 & 11.2 & \textbf{94.3} & \textbf{91.4} & 89.7 & 89.2 & 88.4 & 86.2 & 83.0 & 12.0 & 82.1 & 75.4 & 69.7 & 66.7 & 57.7 & 57.3 & 30.2 \\
  \midrule
  \rowcolor{oursbg}
  \ourmethod & 95.8 & 93.2 & 93.3 & \textbf{92.7} & \textbf{91.2} & \textbf{4.8} & 91.7 & 90.6 & \textbf{89.9} & \textbf{89.5} & \textbf{89.2} & \textbf{88.5} & \textbf{88.9} & \textbf{3.1} & \textbf{82.3} & \textbf{79.7} & \textbf{77.9} & \textbf{76.9} & \textbf{75.9} & \textbf{74.8} & \textbf{9.1} \\
  \bottomrule
  \end{tabular}%
  }
  \label{tab:abl_indomain}
\end{table*}

Tab.~\ref{tab:abl_indomain} reports full in-domain trajectories across ModelNet, ShapeNet, and CO3D.
On ModelNet, FLEG overfits the base session ($\mathcal{A}_b{=}98.3\%$) before falling to 87.3\% by the final session ($\Delta{=}11.2\%$).
By contrast, \ourmethod maintains a stable trajectory, finishing at 91.2\% ($\Delta{=}4.8\%$) and leading FLEG from $\mathcal{A}_3$ onward.
ShapeNet confirms this pattern over six novel sessions: FLEG drops from 94.3\% to 83.0\%, whereas \ourmethod remains at or above 88.5\% throughout, finishing at 88.9\%.
On CO3D, every baseline loses over 20 percentage points ($\Delta{>}20\%$), while \ourmethod retains 74.8\% final accuracy ($\Delta{=}9.1\%$), outperforming FLEG (57.3\%) and ranking first after every session.
Across all three benchmarks, \ourmethod outperforms every published baseline from $\mathcal{A}_3$ onward without storing a single exemplar.
\begin{table*}[t]
  \centering\footnotesize
  \setlength{\tabcolsep}{0.95mm}
  \caption{Session-wise accuracy on cross-domain protocols (\shcod, \mnsonn, \shsonn). $\mathcal{A}_b$ is base-session accuracy; $\mathcal{A}_t$ is accuracy after novel session $t$; $\Delta\downarrow$ is the relative drop. Best results are in \textbf{bold}.}
  \vspace{0.2em}
  \resizebox{\linewidth}{!}{%
  \begin{tabular}{l|ccccccccccc c|cccc c|cccc c}
  \toprule
  \multirow{2}{*}{\textbf{Method}}
  & \multicolumn{12}{c|}{\textbf{\shcod}}
  & \multicolumn{5}{c|}{\textbf{\mnsonn}}
  & \multicolumn{5}{c}{\textbf{\shsonn}} \\
  \cmidrule(lr){2-13}\cmidrule(lr){14-18}\cmidrule(lr){19-23}
  & $\mathcal{A}_{b}$ & $\mathcal{A}_1$ & $\mathcal{A}_2$ & $\mathcal{A}_3$ & $\mathcal{A}_4$ & $\mathcal{A}_5$ & $\mathcal{A}_6$ & $\mathcal{A}_7$ & $\mathcal{A}_8$ & $\mathcal{A}_9$ & $\mathcal{A}_{10}$ & $\Delta$$\downarrow$
  & $\mathcal{A}_{b}$ & $\mathcal{A}_1$ & $\mathcal{A}_2$ & $\mathcal{A}_3$ & $\Delta$$\downarrow$
  & $\mathcal{A}_{b}$ & $\mathcal{A}_1$ & $\mathcal{A}_2$ & $\mathcal{A}_3$ & $\Delta$$\downarrow$ \\
  \midrule
  FT         & 81.0 & 20.2 & 2.3  & 1.7  & 0.8  & 1.0  & 1.0  & 1.3  & 0.9  & 0.5  & 1.6  & 98.0 & 88.4 & 6.4  & 6.0  & 1.9  & 97.9 & 81.4 & 38.7 & 4.0  & 0.9  & 98.9 \\
  \midrule
  LwF        & 81.0 & 57.4 & 19.3 & 2.3  & 1.0  & 0.9  & 0.8  & 1.3  & 1.1  & 0.8  & 1.9  & 97.7 & 88.4 & 35.8 & 5.8  & 2.5  & 97.2 & 81.4 & 47.9 & 14.0 & 5.9  & 92.8 \\
  IL2M       & 81.0 & 45.6 & 36.8 & 35.1 & 31.8 & 33.3 & 34.0 & 31.5 & 30.6 & 32.3 & 30.0 & 63.0 & 88.4 & 58.2 & 52.9 & 52.0 & 41.2 & 81.4 & 53.2 & 43.9 & 45.8 & 43.7 \\
  ScaIL      & 81.0 & 50.1 & 45.7 & 39.1 & 39.0 & 37.9 & 38.0 & 36.0 & 33.7 & 33.0 & 35.2 & 56.5 & 88.4 & 56.5 & 55.9 & 52.9 & 40.2 & 81.4 & 49.0 & 46.7 & 40.0 & 50.9 \\
  EEIL       & 81.0 & 75.2 & 69.3 & 63.2 & 60.5 & 57.9 & 53.0 & 51.9 & 51.3 & 47.8 & 47.6 & 41.2 & 88.4 & 70.2 & 61.0 & 56.8 & 35.7 & 81.4 & 74.5 & 69.8 & 63.4 & 22.1 \\
  FACT       & 81.4 & 76.0 & 70.3 & 68.1 & 65.8 & 63.5 & 63.0 & 60.1 & 58.2 & 57.5 & 55.9 & 31.3 & 89.1 & 72.5 & 68.3 & 63.5 & 28.7 & 82.3 & 74.6 & 69.9 & 66.8 & 18.8 \\
  Semantic   & 80.6 & 69.5 & 66.5 & 62.9 & 63.2 & 63.0 & 61.2 & 58.3 & 58.1 & 57.2 & 55.2 & 31.5 & 88.5 & 73.9 & 67.7 & 64.2 & 27.5 & 81.3 & 70.6 & 65.2 & 62.9 & 22.6 \\
  Microshape & 82.6 & 77.9 & 73.9 & 72.7 & 67.7 & 66.2 & 65.4 & 63.4 & 60.6 & 58.1 & 57.1 & 30.9 & 89.3 & 73.2 & 68.4 & 65.1 & 27.1 & 82.5 & 74.8 & 71.2 & 67.1 & 18.7 \\
  C3PR       & 83.6 & 80.0 & 77.8 & 75.4 & 72.8 & 72.3 & 70.3 & 67.9 & 64.9 & 64.1 & 63.2 & 24.4 & 88.3 & 75.7 & 70.6 & 67.8 & 23.2 & 84.5 & 77.8 & 75.5 & 71.9 & 14.9 \\
  FM         & 87.3 & 86.2 & 84.4 & 82.2 & 80.7 & 79.6 & 78.2 & 76.8 & 76.1 & 74.5 & 72.6 & 16.8 & 87.7 & 84.7 & 81.5 & 79.2 & 9.7  & 90.8 & 86.5 & 86.4 & 85.6 & 5.7 \\
  FLEG       & \textbf{91.7} & 90.5 & 89.0 & 86.8 & 84.9 & 83.3 & 82.3 & 81.1 & 79.8 & 77.8 & 76.8 & 16.2 & 93.8 & 91.9 & 87.5 & 86.8 & 7.5  & 90.9 & 89.1 & 87.1 & 86.3 & 5.1 \\
  \midrule
  \rowcolor{oursbg}
  \ourmethod & 91.4 & \textbf{90.9} & \textbf{90.3} & \textbf{89.2} & \textbf{88.2} & \textbf{87.0} & \textbf{86.0} & \textbf{84.9} & \textbf{84.1} & \textbf{83.5} & \textbf{82.3} & \textbf{10.0} & \textbf{94.3} & \textbf{92.1} & \textbf{89.4} & \textbf{88.7} & \textbf{5.9} & \textbf{93.1} & \textbf{92.3} & \textbf{91.2} & \textbf{90.6} & \textbf{2.7} \\
  \bottomrule
  \end{tabular}%
  }
  \label{tab:abl_xdomain}
\end{table*}

Tab.~\ref{tab:abl_xdomain} reports cross-domain trajectories under synthetic-to-real shifts.
Across the ten novel sessions of \shcod, FLEG drops from 91.7\% to 76.8\% ($\Delta{=}16.2\%$).
Conversely, \ourmethod remains stable under domain shift, finishing at 82.3\% ($\Delta{=}10.0\%$) and leading all published baselines after every novel session.
On \mnsonn, \ourmethod surpasses FLEG from the base session (94.3\% vs.\ 93.8\%) and maintains its lead throughout.
It finishes at 88.7\% with a drop of just $\Delta{=}5.9\%$.
On \shsonn, dual-memory fusion yields an immediate advantage: \ourmethod leads from the base session (93.1\% vs.\ 90.9\%) and finishes at 90.6\% with a relative drop of only 2.7\%, nearly halving the drops of FLEG (5.1\%) and FM (5.7\%).

\subsection{Additional Ablation}
\label{sec:abl_full}

\begin{table*}[t]
  \centering\small
  \setlength{\tabcolsep}{1.2mm}
  \caption{Full identical-feature ablation across all nine benchmarks (last session, five-seed mean; extends Tab.~4). \emph{Balanced} weights each sample by $1/N_{y_i}$ (Sec.~3.3). Novel$\to$base: share of novel test samples predicted as a base class. $^\dagger$Counterfactual using full novel training data (five protocols). Best in \textbf{bold}.}
  \vspace{0.2em}
  \begin{tabularx}{\linewidth}{l *{10}{C}}
    \toprule
    \rowcolor{tabhead}
    \textbf{Setting} & CUB & iNF & Aircraft & MN & SN & CO3D & \shortstack{SN$\Rightarrow$\\CO3D} & \shortstack{MN$\Rightarrow$\\SONN} & \shortstack{SN$\Rightarrow$\\SONN} & Mean \\
    \midrule
    \multicolumn{11}{l}{\emph{Last-session accuracy} $\mathcal{A}_T$ $\uparrow$} \\
    CorrMem (unbalanced) & 82.3 & 44.2 & 34.4 & 84.9 & 82.3 & 65.7 & 74.0 & 84.4 & 85.9 & 70.9 \\
    CorrMem (balanced) & 85.7 & 64.0 & \textbf{44.4} & 90.5 & 88.8 & \textbf{75.6} & 82.0 & 87.9 & \textbf{90.7} & 78.8 \\
    ProtoMem & 85.2 & 64.8 & 37.8 & 88.8 & 87.6 & 67.5 & 80.1 & 86.8 & 88.4 & 76.3 \\
    \rowcolor{oursbg}
    Corr + ProtoMem (\ourmethod) & \textbf{86.2} & \textbf{65.5} & 43.1 & \textbf{91.2} & \textbf{88.9} & 74.8 & \textbf{82.3} & \textbf{88.7} & 90.6 & \textbf{79.0} \\
    \midrule
    \multicolumn{11}{l}{\emph{Harmonic mean} $\mathcal{H}$ $\uparrow$} \\
    CorrMem (unbalanced) & 81.7 & 14.5 & 27.4 & 59.5 & 48.9 & 1.8 & 3.6 & 66.5 & 8.7 & 34.7 \\
    CorrMem (balanced) & 85.6 & 60.2 & \textbf{44.2} & 82.0 & 83.6 & 63.1 & 60.4 & 78.6 & 76.1 & 70.4 \\
    ProtoMem & 85.1 & 62.2 & 37.8 & \textbf{85.2} & \textbf{85.9} & 64.5 & 60.8 & 80.9 & 77.5 & 71.1 \\
    \rowcolor{oursbg}
    Corr + ProtoMem (\ourmethod) & \textbf{86.1} & \textbf{62.5} & 42.9 & 84.9 & 84.6 & \textbf{66.4} & \textbf{62.7} & \textbf{81.3} & \textbf{78.1} & \textbf{72.2} \\
    \midrule
    \multicolumn{11}{l}{\emph{Novel$\to$base errors} (\%) $\downarrow$} \\
    CorrMem (unbalanced) & 13.1 & 89.7 & 78.1 & 56.2 & 66.7 & 99.1 & 97.1 & 39.8 & 95.0 & 70.5 \\
    CorrMem (balanced) & 4.0 & 14.6 & \textbf{32.4} & 25.9 & 20.2 & 43.5 & 5.1 & 12.0 & 13.8 & 19.1 \\
    \quad\emph{+ full-data novel statistics}$^\dagger$ & -- & -- & -- & 5.9 & 4.2 & -- & 0.9 & 0.4 & 1.5 & -- \\
    ProtoMem & \textbf{3.5} & \textbf{11.3} & 36.3 & \textbf{14.2} & \textbf{9.4} & \textbf{24.3} & \textbf{1.2} & \textbf{3.4} & \textbf{6.0} & \textbf{12.2} \\
    \rowcolor{oursbg}
    Corr + ProtoMem (\ourmethod) & \textbf{3.5} & 12.5 & 33.9 & 20.2 & 17.3 & 34.9 & 2.4 & 5.8 & 9.1 & 15.5 \\
    \bottomrule
  \end{tabularx}
  \label{tab:ablation_full}
\end{table*}
\paragraph{Ablation on Identical Features}
\label{sec:abl_ident}
Tab.~\ref{tab:ablation_full} extends Tab.~4 with last-session accuracy and novel-to-base confusion errors on identical frozen features, isolating drowning and few-shot estimation variance once forgetting is eliminated.
Unbalanced CorrMem misclassifies 70.5\% of novel test samples as base classes on average; class balancing cuts this rate to 19.1\% and raises mean $\mathcal{H}$ from 34.7 to 70.4 (and $\mathcal{A}_T$ from 70.9 to 78.8).
To test whether the remaining errors reflect residual sample-size bias, the full-data counterfactual ($^\dagger$) recomputes novel CorrMem statistics from all novel training data under the same balanced weights, dropping novel$\to$base errors to 0.4-5.9\% across all five applicable protocols.
What persists after balancing is therefore few-shot estimation variance rather than class-count bias.
ProtoMem curbs this variance (12.2\% novel$\to$base errors) but ignores feature covariance, lowering mean $\mathcal{A}_T$ to 76.3; fusing both heads combines their strengths to achieve the highest mean $\mathcal{A}_T$ (79.0) and $\mathcal{H}$ (72.2).

%
\begin{table*}[t]
  \centering\small
  \setlength{\tabcolsep}{1.4mm}
  \caption{Bias versus variance after balancing on five point-cloud protocols (identical features, last session, five-seed mean). Top: cosine similarity between five-shot and full-data novel estimates. Middle: balanced CorrMem novel$\to$base errors when swapping in full-data statistics. Bottom: 10 random five-shot supports per seed (50 draws); last row reports mean $\mathcal{H}$ gain of \ourmethod over balanced CorrMem and win rate.}
  \vspace{0.2em}
  \begin{tabularx}{\linewidth}{@{}l *{5}{>{\raggedleft\arraybackslash}X}@{}}
    \toprule
    \rowcolor{tabhead}
    \textbf{Setting} & MN & SN & \shortstack{SN$\Rightarrow$\\CO3D} & \shortstack{MN$\Rightarrow$\\SONN} & \shortstack{SN$\Rightarrow$\\SONN} \\
    \midrule
    \multicolumn{6}{@{}l@{}}{\emph{Cosine similarity to full-data estimate} $\uparrow$} \\
    CorrMem (balanced) weights & 0.477 & 0.460 & 0.598 & 0.432 & 0.452 \\
    ProtoMem (class mean) & 0.907 & 0.927 & 0.947 & 0.881 & 0.896 \\
    \midrule
    \multicolumn{6}{@{}l@{}}{\emph{Statistic swap: CorrMem (balanced) novel$\to$base errors (\%)} $\downarrow$} \\
    Five-shot statistics & 25.9 & 20.2 & 5.1 & 12.0 & 13.8 \\
    \quad + full-data novel means & 0.9 & 0.9 & 0.1 & 0.0 & 0.0 \\
    \quad + full-data second moments & 2.9 & 2.3 & 0.1 & 0.3 & 0.4 \\
    \quad + both from full data & 5.9 & 4.2 & 0.9 & 0.4 & 1.5 \\
    \midrule
    \multicolumn{6}{@{}l@{}}{\emph{Support resampling: novel accuracy (\%, 50 draws)} $\uparrow$} \\
    CorrMem (balanced) & 72.2 $\pm$ 2.6 & 76.6 $\pm$ 1.7 & 44.7 $\pm$ 3.0 & 68.2 $\pm$ 2.3 & 64.7 $\pm$ 2.9 \\
    ProtoMem & 80.6 $\pm$ 2.5 & 83.6 $\pm$ 1.3 & 45.4 $\pm$ 2.9 & 72.6 $\pm$ 2.3 & 69.2 $\pm$ 2.6 \\
    \rowcolor{oursbg}
    \ourmethod & 76.7 $\pm$ 2.4 & 79.1 $\pm$ 1.6 & 47.2 $\pm$ 3.0 & 71.8 $\pm$ 2.3 & 68.3 $\pm$ 2.7 \\
    $\Delta\mathcal{H}$ (\ourmethod $-$ CorrMem; wins) & $+$2.7 (50/50) & $+$1.3 (50/50) & $+$2.2 (50/50) & $+$2.3 (50/50) & $+$2.3 (50/50) \\
    \bottomrule
  \end{tabularx}
  \label{tab:variance}
\end{table*}

\paragraph{Bias versus Variance}
\label{sec:abl_variance}
Tab.~\ref{tab:variance} expands the full-data counterfactual ($^\dagger$) of Tab.~\ref{tab:ablation_full} into the three diagnostic checks behind Sec.~3.4, restricted to the five point-cloud protocols with a full-data novel counterpart.
First, cosine similarity measures how closely a five-shot estimate matches its full-data counterpart: balanced CorrMem weights reach only 0.43-0.60, whereas ProtoMem class means reach 0.88-0.95, showing that the ridge estimate is far noisier under the same $K{=}5$ shots.
Second, the statistic swap tests whether novel$\to$base errors vanish once estimation noise is removed: replacing five-shot novel means (or second moments) with their full-data values, while retaining balanced weights, cuts errors from 5.1-25.9\% to at most 0.9\% (means) or 2.9\% (second moments), confirming that the residual errors stem from estimation noise rather than class counts.
Third, support resampling verifies that the fusion gain is not an artefact of a single support draw: across five seeds with ten random five-shot supports each (50 draws), \ourmethod improves $\mathcal{H}$ over balanced CorrMem by 1.3-2.7 points and wins every draw; while ProtoMem can lead on raw novel accuracy alone, fusion consistently wins on $\mathcal{H}$ by preserving base-novel balance.

%
\begin{table*}[t]
  \centering\footnotesize
  \setlength{\tabcolsep}{0.7mm}
  \caption{Frozen pretrained versus base-adapted encoder (last session, five-seed mean; cells report $\mathcal{A}_T\,/\,\mathcal{H}$; Enc.: frz.\ $=$ frozen, adp.\ $=$ adapted). CorrMem denotes the balanced ridge head. The adapter is trained on the base session only and then frozen, keeping every row exemplar-free and gradient-free in novel sessions. All rows are recomputed on stored features, so the adapted \ourmethod row may differ from Tab.~\ref{tab:ablation_full} by up to 0.2 points.}
  \vspace{0.2em}
  \begin{tabularx}{\linewidth}{@{}ll *{9}{C}@{}}
    \toprule
    \rowcolor{tabhead}
    \textbf{Head} & \textbf{Enc.} & CUB & iNF & Air & MN & SN & CO3D & \shortstack{SN$\Rightarrow$\\CO3D} & \shortstack{MN$\Rightarrow$\\SONN} & \shortstack{SN$\Rightarrow$\\SONN} \\
    \midrule
    ProtoMem & frz. & 74.4\,/\,73.6 & 41.9\,/\,35.3 & 19.8\,/\,19.6 & 87.1\,/\,83.3 & 81.9\,/\,80.8 & 50.8\,/\,45.6 & 71.6\,/\,48.5 & 85.3\,/\,78.0 & 81.7\,/\,72.1 \\
    ProtoMem & adp. & 85.2\,/\,85.1 & 64.8\,/\,62.2 & 37.8\,/\,37.8 & 88.8\,/\,85.2 & 87.6\,/\,85.9 & 67.5\,/\,64.5 & 80.1\,/\,60.8 & 86.8\,/\,80.9 & 88.4\,/\,77.5 \\
    \midrule
    CorrMem & frz. & 75.5\,/\,74.8 & 48.0\,/\,41.0 & 29.2\,/\,29.2 & 90.0\,/\,81.5 & 86.8\,/\,80.6 & 68.0\,/\,50.0 & 78.4\,/\,53.7 & 86.8\,/\,76.0 & 87.9\,/\,72.0 \\
    CorrMem & adp. & 85.7\,/\,85.6 & 64.0\,/\,60.2 & 44.4\,/\,44.2 & 90.5\,/\,82.0 & 88.8\,/\,83.6 & 75.6\,/\,63.1 & 82.0\,/\,60.4 & 87.9\,/\,78.6 & 90.7\,/\,76.1 \\
    \midrule
    \ourmethod & frz. & 76.3\,/\,75.6 & 47.8\,/\,40.6 & 29.5\,/\,29.4 & 90.6\,/\,83.3 & 86.6\,/\,81.6 & 67.4\,/\,50.8 & 78.0\,/\,54.5 & 87.6\,/\,78.4 & 87.3\,/\,73.8 \\
    \rowcolor{oursbg}
    \ourmethod & adp. & 86.2\,/\,86.1 & 65.5\,/\,62.5 & 43.1\,/\,42.9 & 91.2\,/\,84.8 & 88.9\,/\,84.6 & 74.8\,/\,66.3 & 82.3\,/\,62.6 & 88.6\,/\,81.1 & 90.6\,/\,78.1 \\
    \bottomrule
  \end{tabularx}
  \label{tab:frozen}
\end{table*}

\paragraph{Frozen versus Adapted Encoder}
\label{sec:abl_frozen}
Tab.~\ref{tab:frozen} isolates how much of the margin over published baselines comes from base-session adaptation rather than the dual-memory readout, recomputing every head on identical stored features from either the frozen pretrained encoder or the base-adapted one.
Base-session adaptation raises every head, most strongly on fine-grained images (\ourmethod: $+9.9$ on CUB-200, $+17.7$ on iNF200, and $+13.6$ on FGVC-Aircraft in $\mathcal{A}_T$) and on CO3D ($+7.4$), confirming that part of the margin over published methods stems from base adaptation.
Even without the adapter, however, \ourmethod still exceeds the best published $\mathcal{A}_T$ on FGVC-Aircraft and all six point-cloud protocols, trailing only on CUB-200 and iNF200.
Furthermore, fusion improves $\mathcal{H}$ over balanced CorrMem on eight of nine benchmarks under either encoder.

\begin{table*}[t]
  \centering\small
  \setlength{\tabcolsep}{1mm}
  \caption{Hyperparameter sensitivity on ModelNet (exemplar-free, balanced CorrMem; mean of five seeds). Highlighted rows are the defaults. (a)~Fusion weight $\alpha$. (b)~Adapter width $d'$. (c)~CorrMem lift $V$, re-evaluated on the stored features with the lift regenerated at each width. In~(b), each adapter is trained on the base session, saved, and reloaded for the incremental sessions; this, and the re-evaluation in~(c), explains the small differences between the default rows of the three panels.}
  \vspace{0.2em}
  \begin{minipage}[t]{0.32\linewidth}
    \centering
    \vspace{0pt}
    {\small\textbf{(a)} Fusion $\alpha$}\\[0.35em]
    \begin{tabular}{@{}crrrr@{}}
      \toprule
      $\alpha$ & $\mathcal{A}_b$ & $\mathcal{A}_n$ & $\mathcal{A}_T$ & $\Delta\,\downarrow$ \\
      \midrule
      $0.1$ & 95.05 & \textbf{79.49} & 90.23 & 5.07 \\
      $0.3$ & 95.63 & 78.31 & 91.09 & \textbf{4.75} \\
      \rowcolor{oursbg}
      $0.5$ & 95.78 & 76.86 & \textbf{91.18} & 4.80 \\
      $0.7$ & \textbf{95.90} & 74.59 & 90.96 & 5.16 \\
      $0.9$ & 95.89 & 72.63 & 90.66 & 5.45 \\
      \bottomrule
    \end{tabular}
  \end{minipage}\hfill
  \begin{minipage}[t]{0.32\linewidth}
    \centering
    \vspace{0pt}
    {\small\textbf{(b)} Adapter $d'$}\\[0.35em]
    \begin{tabular}{@{}crrrr@{}}
      \toprule
      $d'$ & $\mathcal{A}_b$ & $\mathcal{A}_n$ & $\mathcal{A}_T$ & $\Delta\,\downarrow$ \\
      \midrule
      $32$ & 95.74 & 76.27 & 91.05 & 4.90 \\
      \rowcolor{oursbg}
      $64$ & \textbf{95.82} & 76.82 & 91.21 & 4.82 \\
      $128$ & 95.79 & 77.10 & 91.23 & 4.76 \\
      $256$ & 95.78 & \textbf{77.49} & \textbf{91.30} & \textbf{4.67} \\
      \bottomrule
    \end{tabular}
  \end{minipage}\hfill
  \begin{minipage}[t]{0.32\linewidth}
    \centering
    \vspace{0pt}
    {\small\textbf{(c)} CorrMem lift $V$}\\[0.35em]
    \begin{tabular}{@{}crrrr@{}}
      \toprule
      $V$ & $\mathcal{A}_b$ & $\mathcal{A}_n$ & $\mathcal{A}_T$ & $\Delta\,\downarrow$ \\
      \midrule
      $500$ & 95.38 & \textbf{79.57} & 90.76 & 4.85 \\
      $1000$ & 95.54 & 78.94 & \textbf{91.20} & \textbf{4.54} \\
      \rowcolor{oursbg}
      $2000$ & \textbf{95.78} & 76.59 & 91.15 & 4.83 \\
      $4000$ & 95.76 & 73.76 & 90.81 & 5.17 \\
      \bottomrule
    \end{tabular}
  \end{minipage}
  \label{tab:add_ablation}
\end{table*}
\paragraph{Hyperparameter Ablations}
\label{sec:abl_hyper}
Tab.~\ref{tab:add_ablation} evaluates sensitivity to the default hyperparameters on ModelNet by sweeping the fusion weight $\alpha$, adapter width $d'$, and CorrMem lift $V$ while holding the rest of the pipeline fixed.
Panel~(a) evaluates the fixed logit fusion of Eq.~(10).
Setting $\alpha$ too low (e.g.\ $0.1$) over-weights ProtoMem's class prototypes; while this pushes novel accuracy to its peak ($\mathcal{A}_n{=}79.49\%$), ignoring feature covariance degrades overall last-session accuracy.
Conversely, setting $\alpha$ too high (e.g.\ $0.9$) leans too heavily on balanced CorrMem, preserving base discrimination but re-exposing the few-shot estimation variance of the ridge weights, which depresses novel accuracy and inflates $\Delta$.
The default $\alpha{=}0.5$ balances both heads and achieves the highest overall $\mathcal{A}_T$.
Panel~(b) examines the adapter bottleneck width $d'$.
Widening $d'$ from $32$ to $256$ yields only minor gains in novel-class plasticity while keeping base accuracy flat.
Notably, $\mathcal{A}_T$ shifts by just $0.09$ points between $d'{=}64$ and $d'{=}256$ ($91.21\%$ vs.\ $91.30\%$), confirming that retention stems from the dual-memory readout rather than adapter capacity and justifying $d'{=}64$ as a compact default.
Panel~(c) tests sensitivity to the CorrMem random-feature dimension $V$.
Last-session accuracy varies by less than $0.45$ points across $V{=}500$, $1000$, and $2000$ ($90.76\%$ to $91.20\%$), indicating that CorrMem is robust to the width of the frozen random projection.
$V{=}1000$ and $V{=}2000$ perform nearly identically in $\mathcal{A}_T$ ($91.20\%$ vs.\ $91.15\%$), with $V{=}2000$ achieving the strongest base retention, whereas expanding further to $V{=}4000$ slightly lowers $\mathcal{A}_T$ to $90.81\%$.


\end{document}